\documentclass[11pt]{article}

\newif\ifarxiv
\arxivtrue 

\ifarxiv
  \usepackage[preprint]{tmlr}
\else
  \usepackage{tmlr}
\fi

\usepackage{amsmath,mathtools,bbm}
\usepackage{amsthm}
\usepackage{hyperref}
\usepackage{url}
\usepackage{graphicx}
\usepackage{xcolor}
\usepackage{enumitem}
\usepackage{float}
\usepackage{amssymb}

\newcommand{\E}{\mathbb{E}}

\newcommand{\R}{\mathbb{R}}

\newtheorem{theorem}{Theorem}[section]
\newtheorem{proposition}[theorem]{Proposition}
\newtheorem{lemma}[theorem]{Lemma}

\newtheorem{assumption}[theorem]{Assumption}
\newtheorem{definition}[theorem]{Definition}
\newtheorem{remark}[theorem]{Remark}

\newcommand{\Ff}{\mathcal{F}}
\newcommand{\U}{\mathcal{U}}
\newcommand{\norm}[1]{\left\lVert #1\right\rVert}
\newcommand{\inner}[2]{\left\langle #1,#2\right\rangle}

\newcommand{\eps}{\varepsilon}
\newcommand{\defeq}{\mathrel{:=}}

\DeclareMathOperator{\dist}{dist}

\floatstyle{ruled}
\newfloat{lrvprocedure}{tbp}{lolrv}
\floatname{lrvprocedure}{Algorithm}
\floatstyle{plain}

\providecommand{\one}{{\mathbbm{1}}}

\title{Last-Iterate Convergence of Non-Convex Online SGD with Dependent Data  }

\newcommand{\paperauthors}{Jing An, Xirui Liao, Zihao Ma}
\author{%
 \name Jing An \email jingan1009@sjtu.edu.cn \\
  \addr School of Mathematical Sciences, MOE-LSC \\
  Shanghai Jiao Tong University \\
  Shanghai, 200240, China
  \AND
  \name Xirui Liao \email liaoliaoa@sjtu.edu.cn \\
  \addr School of Mathematical Sciences \\
  Shanghai Jiao Tong University \\
  Shanghai, 200240, China
  \AND
  \name Zihao Ma \email zihao.ma25@imperial.ac.uk \\
  \addr Department of Mathematics \\
  Imperial College London \\
  London,  SW7 2AZ, United Kingdom
}
\date{}

\hypersetup{
  pdftitle={Non-Convex Online SGD with Dependent Data: Last-Iterate Convergence and Temporal Preconditioning},
  pdfsubject={Dependent-data stochastic optimization},
  pdfkeywords={online SGD, dependent data, phi-mixing, gradient domination, mini-batching}
}
\ifarxiv
  \hypersetup{pdfauthor={\paperauthors}}
\else
  \hypersetup{pdfauthor={}}
\fi

\begin{document}

\maketitle

\begin{abstract}
Stochastic gradient descent (SGD) is usually analyzed under the assumption that data samples are independent and identically distributed. In practice, however, samples collected over time are often correlated, which can bias stochastic gradients and slow down the training process. We study online SGD for non-convex optimization problems when the data follow a temporally dependent $\phi$-mixing process. Our analysis explains how the sampling strategy, the rate at which data correlations decay, and the optimization dynamics together determine last-iterate convergence. In particular, we investigate how subsampling and mini-batch sampling methods mitigate the effects of data dependence and how their effectiveness depends on the mixing rate. 
\end{abstract}

\section{Introduction}

We consider the unconstrained optimization problem $\min_{\theta\in \R^d}F(\theta) :=\E_{\xi\sim \pi}[f(\theta; \xi)],$ where $\theta$ is the model parameter, $\xi$ is a data sample, and $\pi$ is the stationary marginal distribution of a data-generating process $\mathbf P$. Computing the full gradient $\nabla F(\theta)$ can be prohibitively expensive for a large dataset or impossible for a data stream whose future observations have not yet arrived. Stochastic gradient descent (SGD) replaces this full calculation with a gradient computed from a small amount of data \citep{robbins1951stochastic,bottou2018optimization}. In its simplest online form,  $$\theta_{t+1} = \theta_t - \eta_t\nabla f(\theta_t;\xi_t),$$ where $\eta_t>0$ is the learning rate, and at each iteration, online SGD queries a sample $\xi_t$ from the data-generating process $\mathbf P$.

SGD has well-established convergence guarantees for convex and strongly convex objectives \citep{polyak1992averaging,nemirovski2009robust,moulines2011nonasymptotic}. For general non-convex problems, many convergence results for SGD show that the gradient becomes small, either at a randomly chosen iteration or on average over training \citep{ghadimi2013stochastic,bottou2018optimization}. However, a small gradient does not by itself mean that the parameters are close to a minimum. We ask whether the current loss $F(\theta_t)$ approaches its minimum value, how quickly it does so, and whether the parameters $\theta_t$ converge to a single solution $\theta_*$. Our \emph{last-iterate} bounds track the loss of the current model directly, while our parameter convergence results describe whether the iterates approach one limiting point.

To obtain such results without convexity, it is useful to relate the size of the gradient to the loss. The Polyak--\L{}ojasiewicz (PL) condition is a classical example \citep{polyak1963gradient,karimi2016linear}. Related gradient lower bounds have been proved for sufficiently wide neural networks near suitable initializations, leading to convergence guarantees without convexity \citep{liu2022loss,allenzhu2019convergence,du2019gradient}. More generally, in the zero-loss setting considered here, we study a \emph{local gradient domination condition},
$\|\nabla F(\theta)\|\geq \alpha F(\theta)^\beta$,
in a region around initialization, where $\alpha>0$ and $\beta\in[1/2,1)$; see also \citet{weissmann2025gradient}. This condition ensures that the gradient cannot be too small relative to the remaining loss. The case $\beta=1/2$ gives the local PL condition with target loss zero. To show that this condition holds in concrete models, \citet{chatterjee2022convergence} explicitly constructs feedforward neural networks with finite width and depth, together with suitable initializations, and verifies the local PL condition for their training loss. Extending this approach to SGD, \citet{anlu2025local} constructs network examples that also satisfy the additional assumptions needed for its convergence results. A key step in these local analyses is to show that the iterates stay in the region where the assumptions hold.



Data dependence creates another challenge. Observations collected over time are often related: consecutive driving frames show similar scenes, and observations along a reinforcement-learning trajectory depend on earlier states and actions \citep{geiger2012kitti,sutton2018reinforcement}. Such dependence can slow convergence and increase the number of observations needed to reach a given accuracy \citep{duchi2012ergodic,ma2022sampling}. We study this issue using a single stationary data stream, with a $\phi$-mixing coefficient $\phi_\xi(k)$ that measures how much information about the past can change the distribution of an observation $k$ steps later. The condition $\phi_\xi(k)\to0$ means that this influence vanishes as the time gap grows; see \citet{doukhan1994mixing,bradley2005mixing} for background on mixing. The main difficulty is that the current parameter $\theta_t$ depends on earlier samples and is therefore linked to the next observation. As a result, the expected stochastic gradient given the algorithm's history may differ from $\nabla F(\theta_t)$, even when averaging over the stationary distribution gives the correct gradient at every fixed parameter. This \emph{conditional bias} is a central obstacle in the analysis of SGD with dependent data \citep{duchi2012ergodic,doan2020markov}.

We study two sampling rules that can reduce conditional bias, which were considered for convex objectives by \citet{ma2022sampling}. \emph{Subsampling} keeps one observation every $r$ time steps and skips those in between.  \emph{Mini-batch sampling} which averages gradients from $B$ consecutive observations at a fixed parameter. We analyze how these rules control conditional bias and variance under local gradient domination and loss-dependent noise. Squared bias enters our descent bounds at order $\eta_t$, while variance enters at order $\eta_t^2$. We distinguish update, observation, and gradient-evaluation costs when comparing the methods.

\subsection{Related work}

\paragraph{Local convergence and loss-dependent noise.}
Over-parametrized neural network analyses prove convergence by controlling training near initialization \citep{allenzhu2019convergence,du2019gradient}. \citet{chatterjee2022convergence} instead studies fixed finite width and depth, using smooth activations with positive derivatives, linearly independent inputs, and suitable initial weights. Thus, the input dimension must be at least the number of training examples. \citet{anlu2025local} extend this approach to SGD under an additional local assumption, proving convergence with positive probability. \citet{dereich2024lojasiewicz} study parameter convergence on the event that the iterates remain bounded, while \citet{weissmann2025gradient} give almost sure last-iterate loss rates under gradient domination. Fast convergence with noise that vanishes at a shared minimizer is also studied by \citet{gower2019sgd} and \citet{vaswani2019painless}. Our dependent data analysis requires conditional noise bounds at the current iterate, which unconditional bounds at a fixed parameter do not directly provide. In particular, fitting all training samples does not by itself show that a dependent stream satisfies these conditional bounds.

\paragraph{Dependent observations and sampling.}
Classical stochastic approximation covers Markovian noise \citep{kushner2003stochastic,borkar2008stochastic}; \citet{agarwal2013dependent} study generalization with mixing data. Existing work covers gradient methods driven by Markov chains \citep{sun2018markov,even2023markovian}, methods that do not require knowing the mixing time \citep{dorfman2022mixing}, and constrained non-convex problems under more general dependent sampling \citep{alacaoglu2023dependent}. \citet{tadic2015convergence} proves convergence to one point under noise assumptions covering Markovian settings. \citet{kar2026markovian} give high probability PL-SGD loss bounds valid for all iterations; \citet{sarkar2026plmarkov} improve the dependence on mixing time and include a local-PL extension. The closest sampling comparison is \citet{ma2022sampling}, who study subsampling and mini-batch sampling for convex objectives. Their analysis measures sample complexity, so progress per update should be distinguished from progress at a fixed observation budget. Our focus is the joint role of local geometry, loss-dependent conditional noise, and sampling in controlling last-iterate loss and the chance of leaving the local region, including exponents beyond the classical PL condition. Our assumptions are not uniformly weaker than those in
existing dependent-data analyses: loss-proportional conditional moments,
confinement, and low-loss initialization restrict the problem class.
Local last-iterate rates and confinement are already available for
unbiased stochastic oracles \citep{anlu2025local,weissmann2025gradient}.
The additional issue addressed here is the conditional bias created by
the dependent stream at the current iterate. In this work, Lemmas~\ref{lem:mixingrate-subsampling}
and~\ref{lem:batch-bounds} connect that bias and the centered fluctuations
to the sampling gaps and batch sizes. 


\section{Preliminaries }
\label{sec:setup}

Let $\{\xi_t\}_{t\geq 0}$ be a stationary process taking values in a standard Borel space \(\mathcal X\), with marginal law \(\pi\).  We focus on the standard optimization problem 
\begin{equation}
  \min_{\theta\in \R^d}F(\theta)
  \defeq
  \E_{\xi\sim\pi}[f(\theta;\xi)].
  \label{eq:objective}
\end{equation}
Throughout this work, we need $F\geq 0$ and state several assumptions, including geometry assumptions for the objective $F$ (Assumption \ref{ass:geometry}) and gradient noise assumptions (Assumptions \ref{assumpt:noise1}-\ref{assumpt:noise2}).
\begin{assumption}
\label{ass:geometry}
Let $\U_0\subset \U\subset \U_1\subset\mathbb R^d$ be nonempty compact sets with $d_0:=\dist(\U_0,\U^c)>0$ and $d_1:=\dist(\U,\U_1^c)>0$. We assume the following
\begin{enumerate}[label=(\roman*)]
  \item \textbf{$C_L-$smoothness:} There exists a constant $C_L>0$ such that for all $\theta_1,\theta_2 \in \U_1$, $ \norm{\nabla F(\theta_1)-\nabla F(\theta_2)} \le C_L \norm{\theta_1-\theta_2}$.
 \item \textbf{Confinement near boundary:} There exists $l_0>0$ such that $\inf_{\theta\in\U\setminus\U_0}F(\theta)\ge l_0$.
  \item \textbf{Local gradient domination on $\U$:}  There exist constants $\alpha>0$ and $\beta\in[1/2,1)$ such that  $ \norm{\nabla F(\theta)}^2
    \ge \alpha F(\theta)^{2\beta}$ holds for every $\theta\in\U$.
\end{enumerate}
By compactness and continuity, there exists $\overline{C} > 0$ such that $\max_{\theta \in \U_1} \|\nabla F(\theta)\| = \overline{C}$.
\end{assumption}
We briefly discuss the assumptions here. (i) is standard. (iii) can be verified in several machine learning problems as discussed in \cite{weissmann2025gradient}. When $\beta=1/2$, it is the local Polyak--\L{}ojasiewicz condition with target loss zero, and larger values of \(\beta\) describe flatter local geometry.  (ii) was used in \cite{anlu2025local} in order to separate the region of small loss from the
outer part of $\U_0$.  Together with control of the
gradient growth, it helps bound the probability of leaving the
local region. Building on the construction of
\citet{chatterjee2022convergence}, they also give finite-width,
finite-depth neural network examples satisfying both a local
PL condition and this additional condition (ii), with suitable
restrictions on the trainable parameters.

We also need an upper bound on the gradient in terms of the loss. The next lemma gives such a bound locally for a non-negative smooth function. (The proof is given in Appendix~\ref{app:c1}.)
\begin{lemma}\label{lem:gradient_upbd}
Suppose that $F : \mathbb{R}^d \to \mathbb{R}$ is a non-negative function, and $\nabla F$ is Lipschitz continuous in $\R^d$ 
with the constant $C_L$. Given a large compact set $\U_1 \supset \U$, there exists $\overline{C} > 0$ such that $\max_{\theta \in \U_1} \|\nabla F(\theta)\| = \overline{C}$. Then as long as  
$d_1 := \dist(\U,\U_1^c)\geq \overline{C}/C_L$, we have that, for any $\theta \in \U$, $~\|\nabla F(\theta)\|^2 \leq 2C_L F(\theta)$.
\end{lemma}

\paragraph{Notations:} We distinguish the raw observation index $m$ from the SGD update index $t$. For the sampling-based convergence analysis, let $\{\mathcal F_t\}_{t\ge0}$ be the pre-update filtration, containing the initialization and the observations already used before a new stochastic gradient is sampled; in particular, $\theta_t$ is $\mathcal F_t$-measurable. We write $\E_t[\cdot]=\E[\cdot\mid\Ff_t]$. For nonempty sets $A,B\subseteq\mathbb R^d$, we use
$\dist(A,B):=\inf\{\|a-b\|:a\in A,\ b\in B\}$. In numerical experiments, Zipf means the Zipf distribution. We also often use $a_t:= \frac{\eta_t\sigma\kappa_t^2}{2}+\frac{C_L\eta_t^2\sigma v_t}{2}+C_L \eta_t^2\sigma \kappa_t^2$.
\subsection{Dependence of data generation process}
We adopt the definition from \cite{agarwal2013dependent} to quantify the dependence of the streaming data. This $\phi$-mixing coefficient measures how much knowledge of the past
can change the distribution of a later observation.

\begin{definition}[$\phi$-mixing process]\label{def:raw-mixing}
Let $\{\xi_m\}_{m\ge1}$ be a stationary process on a standard Borel
state space $\mathcal X$ with marginal law $\pi$. Define its raw-data history
$\mathcal H_m:=\sigma(\xi_1,\ldots,\xi_m)$, with trivial $\mathcal H_0$, and
$d_{\mathrm{TV}}(\mu,\nu):=\sup_C|\mu(C)-\nu(C)|$, where $C$ ranges over measurable subsets of $\mathcal X$.
For an integer lag $k\ge1$, define
\[
    \phi_\xi(k)
    :=
    \sup_{\substack{
        m\ge0,\, A\in\mathcal H_m\\\mathbb P(A)>0
    }}
    2\,d_{\mathrm{TV}}
    \left(
        \mathbb P(\xi_{m+k}\in \cdot \mid A),
        \pi
    \right)
\]
The process is called $\phi$-mixing if $\phi_\xi(k)\to0$ as $k\to\infty$.
Here $m$ and $k$ are measured in raw observation time, independently of the sampling rule.
\end{definition}
\subsection{Stochastic gradient decomposition}\label{sec:sg-decomposition}
We write the general SGD update as
\begin{equation}
    \theta_{t+1} =\theta_t-\eta_tG_t, 
\end{equation}
where \(G_t\) is a newly sampled stochastic gradient. Both $G_t$ and $\theta_{t+1}$ are $\mathcal F_{t+1}$-measurable, while $\theta_t$ is $\mathcal F_t$-measurable. We define the dependence bias and centered fluctuation as
\begin{equation}
  b_t\defeq\E_t[G_t]-\nabla F(\theta_t),
  \qquad
  \eps_t\defeq G_t-\E_t[G_t],
  \qquad
  \E_t[\eps_t]=0,
\end{equation}
so that the stochastic gradient $G_t$ has the decomposition
\begin{equation}
    G_t = \nabla F(\theta_t) + b_t + \eps_t.
\end{equation}
Here $b_t$ is $\mathcal F_t$-measurable, whereas $\eps_t$ is $\mathcal F_{t+1}$-measurable and has conditional mean zero given $\mathcal F_t$. Throughout this work, we will also heavily utilize the local events 
\begin{equation}
    \Omega_t := \{\theta_k\in \U_0,\ \forall~k\le t\},
\qquad
\Omega_\infty := \bigcap_{t=0}^\infty \Omega_t.
\end{equation}
Here, $\{\Omega_t\}_{t\geq0}$ is a decreasing sequence of events such that $ \Omega_{t+1}\subseteq\Omega_t,~\Omega_t\in\mathcal F_t$.

\begin{assumption}
\label{assumpt:noise1}
There are positive deterministic sequences \(\{\kappa_t\}_{t\ge0}\) and \(\{v_t\}_{t\ge0}\) such that, almost surely, for some constant $\sigma>0$, 
\begin{equation}
    \norm{b_t}^2 \one_{\Omega_t}
  \le
  \sigma\kappa_t^2F(\theta_t)\one_{\Omega_t},\qquad
  \E_t[\norm{\eps_t}^2]\one_{\Omega_t}
  \le
  \sigma v_tF(\theta_t)\one_{\Omega_t}.
\end{equation}

\end{assumption}
Assumption~\ref{assumpt:noise1} requires both the squared bias
and the conditional variance to decrease with the loss.
It is connected to the weak-growth condition studied by
\citet{vaswani2019fast} and the loss-dependent noise model of
\citet{wojtowytsch2023noise}.
Our formulation is local and conditional, and it allows the
next stochastic gradient to be biased.
The coefficient $\kappa_t$ controls the remaining bias under
the chosen sampling rule, while $v_t$ controls the centered
fluctuation.

To obtain concrete bounds on $\kappa_t$ and $v_t$ for
different sampling rules, we impose a moment condition on
the individual sample gradients.
\begin{assumption}\label{assumpt:noise2}
    Assume the stationary consistency identity $ \int\nabla f(\theta;z)\,\pi(dz)=\nabla F(\theta)$ for all $\theta\in \U$.
For some fixed $p\geq2$ and $K_p<+\infty$, as well as the same $\sigma>0$ as in Assumption \ref{assumpt:noise1}, we assume that, for every
observation index $i$ used in the update at time $t$, almost surely on
$\Omega_t$,
\begin{equation}
\label{noise:direct-conditional-p}
\begin{aligned}
    \Big(&\mathbb E_t\!\left[
      \|\nabla f(\theta_t;\xi_i)-\nabla F(\theta_t)\|^p
    \right]+\int
      \|\nabla f(\theta_t;z)-\nabla F(\theta_t)\|^p\,\pi(dz)
    \Big)^{2/p}
    \leq\sigma K_p F(\theta_t).
\end{aligned}
\end{equation}
\end{assumption}

In (\ref{noise:direct-conditional-p}), the first term controls the sample gradient error under the
conditional law of the next observations. The second controls
the same error under the stationary law. Both are evaluated
at the current parameter $\theta_t$.
The stationary consistency identity does not imply
$\mathbb E_t[G_t]=\nabla F(\theta_t)$: the parameter
$\theta_t$ depends on earlier observations, which can also
affect the distribution of the samples used in $G_t$. The conditional expectations in Assumptions~\ref{assumpt:noise1}--\ref{assumpt:noise2} are taken with respect to the pre-update history $\mathcal F_t$, while the raw-data history $\mathcal H_m$ defines the mixing coefficient.

To illustrate how our assumptions can be verified, we provide an
example with a finite training set in Appendix~\ref{sec:mixing},
for which Assumptions~\ref{assumpt:noise1}
and~\ref{assumpt:noise2} hold. In addition,
Appendix~\ref{rev:joint} presents a non-convex matrix-sensing example that satisfies Assumptions~\ref{ass:geometry}, \ref{assumpt:noise1}, and~\ref{assumpt:noise2} simultaneously.

The next lemma separates the optimization argument from
the sampling specific estimates. Once $\kappa_t$ and $v_t$
have been bounded, it gives a common descent inequality
for the different sampling rules.

\begin{lemma}
\label{lem:one-step}
Suppose Assumptions~\ref{ass:geometry} and \ref{assumpt:noise1} hold and $0<\eta_t\le \frac{1}{4C_L}$. With $a_t= \frac{\eta_t\sigma\kappa_t^2}{2}+\frac{C_L\eta_t^2\sigma v_t}{2}+C_L \eta_t^2\sigma \kappa_t^2 $, $d_1= \dist(\U,\U_1^c)\geq \overline{C}/C_L$, we then have the following localized one-step descent:
\begin{equation}\label{eqn:one-step}
        \E\left[
        F(\theta_{t+1})\one_{\Omega_{t+1}}
    \right]\leq (1+a_t) \E\left[
        F(\theta_{t})\one_{\Omega_{t}}
    \right] - \frac{\alpha \eta_t}{4}\E\left[
        F(\theta_{t})^{2\beta}\one_{\Omega_{t}}
    \right].
\end{equation}
\end{lemma}

\section{Main results: localized last-iterate convergence}
We now apply the one-step descent bound~\eqref{eqn:one-step} to online SGD with dependent data. We consider subsampling and consecutive mini-batch sampling, and explain how each scheme controls the conditional bias and variance. For each scheme, we treat two cases: the local PL case $\beta=1/2$ and the more general case $\beta\in(1/2,1)$. This distinction matters because a fixed sampling rule and a constant step size can suffice in the PL case, whereas our results for $\beta>1/2$ use decreasing step sizes and growing sampling gaps or batch sizes. Throughout this section and the corresponding proofs, $\theta_0$ is deterministic, and the step sizes, sampling gaps, and batch sizes are preassigned deterministic sequences, which may vary with $t$.
\subsection{Subsampling}
Subsampling updates the parameter using selected observations and skips those in between. Let $r_t\ge1$ be an integer gap, we define the observation times by \(s_{0}=0\), and $ s_{t+1}=s_{t}+r_t,
~ t\ge0$. At iteration \(t\), the algorithm uses the next retained observation $\xi_{s_{t+1}}$:
\begin{equation}
  G_t=\nabla f(\theta_t;\xi_{s_{t+1}}),
  \qquad
  \theta_{t+1}=\theta_t-\eta_tG_t.
  \label{eq:subsampling-update}
\end{equation}
The pre-update filtration is $\mathcal F_t=\sigma(\theta_0,\xi_{s_1},\ldots,\xi_{s_t})\subseteq\mathcal H_{s_t}$, and the next retained observation is $\xi_{s_{t+1}}=\xi_{s_t+r_t}$, so it is separated from the most recent raw-data history at $s_t$ by \(r_t\) original time steps.

The next lemma gives the resulting coefficients in the conditional bias and fluctuation bounds.
\begin{lemma}\label{lem:mixingrate-subsampling}
For subsampling update~(\ref{eq:subsampling-update}), suppose the data process satisfies Definition~\ref{def:raw-mixing} and Assumption~\ref{assumpt:noise2} holds. Then Assumption~\ref{assumpt:noise1} holds with the some constant $\sigma>0$ and coefficients
$$\kappa_t^2
  =K_p\phi_\xi(r_t)^{2-2/p},\qquad 
  v_t=K_p,$$
  where $p\ge2$ and $K_p<\infty$ are as in Assumption~\ref{assumpt:noise2}.
\end{lemma}
We begin with the local PL case. With a fixed gap, the following theorem gives geometric loss decay per SGD update when the bias and fluctuation bounds are small enough relative to the local gradient domination constant.
\begin{theorem}
\label{thm:subsampling-pl}
Consider online SGD with subsampling~(\ref{eq:subsampling-update}) along the data process as in
Definition~\ref{def:raw-mixing}, with a fixed integer gap $r_t\equiv r\ge1$ and a constant step size $\eta_t\equiv\eta>0$. Suppose Assumption~\ref{ass:geometry} holds with $\beta=1/2$, and Assumptions~\ref{assumpt:noise1} and~\ref{assumpt:noise2} hold.
Let $0<\eta\le\min\left\{\frac1{4C_L},\frac{6}{\alpha}\right\}$,
and PL condition coefficient $\alpha\geq \sigma \left(9 K_p \phi_\xi(r)^{2-2/p}+\frac{3K_p}{2}\right)$, and set 
\[
 \rho_r=1-\frac{\alpha\eta}{6}\in(0,1),\qquad
 K_*=4C_L+2\sigma K_p \phi_\xi(r)^{2-2/p}+\sigma K_p.
\]
For any $\delta\in(0,1)$, if the initialization $\theta_0\in\U_0$ satisfies $$ \frac{\eta\sqrt{K_*F(\theta_0)}}
      {d_0(1-\sqrt{\rho_r})}
 +\frac{\rho_rF(\theta_0)}
      {l_0(1-\rho_r)}
 \le\delta,$$ then with probability at least $1-\delta$, the sequence $\{\theta_t\}_{t\ge 0 }$ converges to a point $\theta_*\in\U_0$ where $F(\theta_*)=0$. Moreover, for every $\gamma\in[1,\rho_r^{-1})$,
\begin{equation*}
    \lim_{t\to \infty} \gamma^t F(\theta_t) = 0,\qquad\text{almost surely on }\Omega_\infty.
\end{equation*}
\end{theorem}
When $\beta>1/2$, the lower bound on $\|\nabla F(\theta)\|^2$ in
Assumption~\ref{ass:geometry} decreases faster than the loss as
$F(\theta)\to0$. To control the error term in~\eqref{eqn:one-step},
we use diminishing step sizes and gradually increase the gap between
successive retained observations.

\begin{theorem}
\label{thm:subsampling-flat}
Consider online SGD with subsampling~\eqref{eq:subsampling-update}
along the data process as in
Definition~\ref{def:raw-mixing}. Suppose Assumption~\ref{ass:geometry}
holds with $\beta\in(1/2,1)$, and Assumptions~\ref{assumpt:noise1}
and~\ref{assumpt:noise2} hold. Choose the step sizes $\eta_t$ and the
increasing sequence of gaps $r_t\ge1$ so that
\[
  0<\eta_t\le\frac{1}{4C_L},\qquad
  \sum_{t=0}^\infty\eta_t=\infty,\qquad
  \sum_{t=0}^\infty\eta_t^2<\infty,\qquad
  \sum_{t=0}^\infty\eta_t\phi_\xi(r_t)^{2-2/p}<\infty.
\]
Let $a_t$ be as in Lemma~\ref{lem:one-step}, with $\kappa_t^2$ and
$v_t$ given by Lemma~\ref{lem:mixingrate-subsampling}, and set
\[
  K_t=4C_L+2\sigma K_p\phi_\xi(r_t)^{2-2/p}+\sigma K_p,\qquad
  A=\sum_{t=0}^\infty a_t<\infty,\qquad
  \bar a=\sup_{t\ge0}a_t.
\]
For any $\delta\in(0,1)$, if the initialization $\theta_0\in\U_0$ satisfies
\[
 F(\theta_0)   e^A
  \left(\frac{1}{d_0^2}\sum_{t=0}^\infty\eta_t^2K_t
        +\frac{1}{l_0}\right)\le\delta,
\]
then, with probability at least $1-\delta$, the iterates remain in
$\U_0$ and converge to a point $\theta_*\in\U_0$ satisfying
$F(\theta_*)=0$.

Let $T_t=\sum_{s=0}^{t-1}\eta_s$. For every $\theta_0\in\U_0$ and
$t\ge0$, the localized expected loss satisfies
\begin{equation}
\label{eq:flat-rate}
  \E[F(\theta_t)\one_{\Omega_t}]
  \le e^A F(\theta_0)
  \left[1+\frac{\alpha(2\beta-1)}{4(1+\bar a)}
              F(\theta_0)^{2\beta-1}T_t\right]^{-1/(2\beta-1)}.
\end{equation}
Moreover, for every $\gamma\in(0,1/(2\beta-1))$,
\[
  \lim_{t\to\infty}T_t^\gamma F(\theta_t)=0,
  \qquad\text{almost surely on }\Omega_\infty.
\]
\end{theorem}

We prove both theorems in Appendix~\ref{app:subsampling-proofs}.
Here we discuss how initialization and the sampling schedule affect
the convergence guarantees.

For $\theta_0\in\U_0$, a sufficiently small initial loss ensures that
the iterates converge with the stated high probability. The loss
rates hold on the confinement event $\Omega_\infty$. Since
$F(\theta_t)\to 0$ on this event, continuity of $F$ implies that
every limit point of the iterates is a zero-loss minimizer.
One should keep in mind that, at each finite iteration,
\eqref{eq:flat-rate} bounds the loss multiplied by the confinement
indicator and thus gives no information about the loss after exit.
The bound should therefore be read together with the probability
of confinement.

To understand the conditions on the sampling schedule, recall that
the bias and variance terms in the one-step error coefficient $a_t$
are proportional to $\eta_t\kappa_t^2$ and $\eta_t^2v_t$,
respectively. For subsampling, $v_t=K_p$ is constant, so the usual
condition $\sum_t\eta_t^2<\infty$ suffices to control the cumulative
variance. Controlling the cumulative bias requires the additional
condition $\sum_t\eta_t\kappa_t^2<\infty$, which determines how
quickly the subsampling gaps must grow when $\beta>1/2$.

Finally, the convergence rates are expressed in terms of the number
of parameter updates. Performing $t$ subsampling updates requires a
data stream of length $s_t=\sum_{k<t}r_k$, whereas $t$ consecutive
mini-batch updates use $S_t=\sum_{k<t}B_k$ observations.
Thus, a faster rate per update does not necessarily translate into
a smaller loss for the same number of observations.


\subsection{Mini-batch sampling}
\label{sec:mini-batch}
 Mini-batch sampling consecutively uses every observation. At each iteration, it computes gradients from the next block at the same parameter and averages them to make one update. 
Let $\{B_t\}_{t\ge0}\) be integer batch sizes and set $ S_t\defeq\sum_{s=0}^{t-1}B_s,
 ~S_0=0$. 
At iteration \(t\), we use the next consecutive block to update, so that the stochastic gradient and the corresponding filtration are
\begin{equation}
  G_t
  =\frac1{B_t}
  \sum_{j=1}^{B_t}
  \nabla f(\theta_t;\xi_{S_t+j}),
  \qquad
  \Ff_t
  =
  \sigma(\theta_0,\xi_1,\ldots,\xi_{S_t}).
  \label{eq:minibatch-update}
\end{equation}
The first observation in the new block is only one time step beyond this history. Later observations are farther away, so their conditional bias can be bounded using the mixing coefficient at larger gaps. Averaging these bounds reduces the bias contribution, while averaging the gradients can also reduce random fluctuations. The next lemma accounts for both effects and retains the dependence within each batch.

\begin{lemma}
\label{lem:batch-bounds}
For the mini-batch update~\eqref{eq:minibatch-update}, suppose the
data process satisfies Definition~\ref{def:raw-mixing} and
Assumption~\ref{assumpt:noise2} holds. Then
Assumption~\ref{assumpt:noise1} holds with the same constant $\sigma>0$
and coefficients
\begin{equation}
\label{mb:lp-coefficient-formulas}
  \kappa_{B_t}^2=K_p\left(\frac{1}{B_t}\sum_{j=1}^{B_t}
            \phi_\xi(j)^{1-1/p}\right)^2,\qquad
  v_{B_t}=\frac{K_p}{B_t}+
    \frac{2K_p}{B_t^2}\sum_{k=1}^{B_t-1}(B_t-k)\phi_\xi(k)^{1-1/p},
\end{equation}
where $p\ge2$ and $K_p<\infty$ are as in Assumption~\ref{assumpt:noise2}.
The sum in $v_t$ is zero when $B_t=1$.
\end{lemma}
These formulas also apply to a fixed batch size $B$. The first term in $v_t$ comes from the individual gradient fluctuations, while the second bounds the covariances between different observations in the batch. The bias coefficient averages the mixing bounds over the whole block, rather than using only the bound for its first observation.

Lemma~\ref{lem:batch-bounds} also gives asymptotic bounds on $\kappa_t^2$ and $v_t$ as $B_t\to\infty$, depending on how quickly $\phi_\xi(k)^{1-1/p}$ decays. In particular, if $\sum_{k\ge1}\phi_\xi(k)^{1-1/p}<\infty$, then $\kappa_t^2=O(B_t^{-2})$ and $v_t=O(B_t^{-1})$. 

We now apply these mixing coefficient bounds to the convergence analysis. As with subsampling, we first consider the local PL case. A fixed batch size suffices when the resulting bias and fluctuation bounds are small enough relative to the gradient lower bound. In the following statement, $\kappa_B =\kappa_{B_t}$ and $v_B = v_{B_t}$ in (\ref{mb:lp-coefficient-formulas}) with $B_t\equiv B\geq 1$.
\begin{theorem}
\label{thm:minibatch-pl}
Consider online SGD with mini-batch sampling~\eqref{eq:minibatch-update}
along the data process as in
Definition~\ref{def:raw-mixing}. Fix the batch size $B_t\equiv B\ge1$
and the step size $\eta_t\equiv\eta>0$.
Suppose Assumption~\ref{ass:geometry} holds with $\beta=1/2$, and
Assumptions~\ref{assumpt:noise1} and~\ref{assumpt:noise2} hold. Let
$0<\eta\le\frac{1}{4C_L},~
  \eta<\frac{6}{\alpha}$, and PL condition coefficient $
  \alpha\ge\sigma\left(9\kappa_B^2+\frac{3v_B}{2}\right)$,
and set
\[
  \rho_B=1-\frac{\alpha\eta}{6}\in(0,1),\qquad
  K_*=4C_L+2\sigma\kappa_B^2+\sigma v_B.
\]
For any $\delta\in(0,1)$, if the initialization $\theta_0\in\U_0$ satisfies
\[
  \frac{\eta\sqrt{K_* F(\theta_0)}}{d_0(1-\sqrt{\rho_B})}
  +\frac{\rho_B F(\theta_0)}{l_0(1-\rho_B)}\le\delta,
\]
then, with probability at least $1-\delta$, the iterates remain in
$\U_0$ and converge to a point $\theta_*\in\U_0$ satisfying
$F(\theta_*)=0$.
Moreover, for every $\gamma\in[1,\rho_B^{-1})$,
\[
  \lim_{t\to\infty}\gamma^t F(\theta_t)=0,
  \qquad\text{almost surely on }\Omega_\infty.
\]

\end{theorem}

For $\beta>1/2$, we again use diminishing step sizes. We let the batch size grow so that the accumulated bias is finite. Remark~\ref{app:rmk} also demonstrates quantitatively how the required growth depends on the decay of the mixing coefficient.
\begin{theorem}
\label{thm:minibatch-flat}
Consider online SGD with mini-batch sampling~\eqref{eq:minibatch-update}
along the data process as in
Definition~\ref{def:raw-mixing}. Suppose Assumption~\ref{ass:geometry}
holds with $\beta\in(1/2,1)$, and Assumptions~\ref{assumpt:noise1}
and~\ref{assumpt:noise2} hold.  Choose the step sizes $\eta_t$ and the
increasing sequence of batch sizes $B_t\ge1$ so that
\[
  0<\eta_t\le\frac{1}{4C_L},\qquad
  \sum_{t=0}^\infty\eta_t=\infty,\qquad
  \sum_{t=0}^\infty\eta_t^2<\infty,\qquad
  \sum_{t=0}^\infty\eta_t\kappa_t^2<\infty.
\]
Let $a_t$ be as in Lemma~\ref{lem:one-step}, with $\kappa_t^2$ and
$v_t$ given by Lemma~\ref{lem:batch-bounds}, and set
\[
  K_t=4C_L+2\sigma\kappa_t^2+\sigma v_t,\qquad
  A=\sum_{t=0}^\infty a_t<\infty,\qquad
  \bar a=\sup_{t\ge0}a_t.
\]
For any $\delta\in(0,1)$, if the initialization $\theta_0\in\U_0$ satisfies
\[
  F(\theta_0) e^A
  \left(\frac{1}{d_0^2}\sum_{t=0}^\infty\eta_t^2K_t
        +\frac{1}{l_0}\right)\le\delta,
\]
then, with probability at least $1-\delta$, the iterates remain in
$\U_0$ and converge to a point $\theta_*\in\U_0$ satisfying
$F(\theta_*)=0$.

Let $T_t=\sum_{s=0}^{t-1}\eta_s$. For every $\theta_0\in\U_0$ and
$t\ge0$, the localized expected loss satisfies
\begin{equation}
\label{eq:minibatch-flat-rate}
  \E[F(\theta_t)\one_{\Omega_t}]
  \le  e^A F(\theta_0)
  \left[1+\frac{\alpha(2\beta-1)}{4(1+\bar a)}
              F(\theta_0)^{2\beta-1}T_t\right]^{-1/(2\beta-1)}.
\end{equation}
Moreover, for every $\gamma\in(0,1/(2\beta-1))$,
\[
  \lim_{t\to\infty}T_t^\gamma F(\theta_t)=0,
  \qquad\text{almost surely on }\Omega_\infty.
\]
\end{theorem}
We prove both theorems in Appendix~\ref{app:minibatch-proofs}.
Theorems~\ref{thm:subsampling-flat} and~\ref{thm:minibatch-flat}
give the same rate in terms of the cumulative step size $T_t$.
The difference lies in how the sampling schedule controls the bias.
For subsampling, the bias bound depends on the mixing coefficient
at a single lag $r_t$. For mini-batch sampling, it depends on the
average of $\phi_\xi(j)^{1-1/p}$ over the entire batch.

To see what this means for the choice of $B_t$, suppose that
$\sum_{k=1}^\infty\phi_\xi(k)^{1-1/p}<\infty$.
Lemma~\ref{lem:batch-bounds} then gives
$\kappa_t^2=O(B_t^{-2})$ and $v_t=O(B_t^{-1})$.
Thus, $\sum_{t=0}^\infty\eta_t/B_t^2<\infty$ suffices to control the
cumulative bias. For example, take $\eta_t=\eta_0(t+1)^{-\gamma}$
with $0<\eta_0\le1/(4C_L)$ and $1/2<\gamma<1$. We can then choose
$B_t=\lceil(t+1)^\nu\rceil$ for any $\nu>(1-\gamma)/2$. Remark~\ref{app:rmk} discusses how this choice
depends on the mixing rate when $\phi_\xi(k)$ decays polynomially.

In the phase retrieval experiments in Section~\ref{sec:exp-synthetic},
we compare subsampling and mini-batch sampling over the same number
of parameter updates. Both methods reduce fluctuations in the test
loss compared with ordinary SGD. In these experiments, larger gaps
and batch sizes can also lead to lower test losses.

\section{Numerical experiments}
\label{sec:experiments}
We study how temporal dependence affects SGD and how subsampling and
mini-batch sampling change its training behavior. We consider a synthetic phase
retrieval problem and image classification on the Street View House Numbers (SVHN) dataset. In both settings,
we vary temporal dependence while keeping the stationary distribution
of the observations fixed. We compare sampling strategies over the
same number of parameter updates and explain the corresponding data
and computation costs below.

\subsection{Phase retrieval with temporally dependent observations}
\label{sec:exp-synthetic}

\paragraph{Data generation.}
We generate a stationary sequence of states $S_t\in\{-1,1\}$ that
remain constant within random blocks. At each renewal, we draw a block
length $W\sim\mathrm{Zipf}(a+2)$ and an independent sign, with equal
probability of $-1$ and $1$. Smaller values of $a>0$ give a heavier tail
for the block lengths, making long periods of persistence more common.
To make the process stationary from the start, we draw the length of
the block containing the first observation from $\mathrm{Zipf}(a+1)$
and choose the initial position uniformly within that block.

Let $w^\star\in\mathbb R^{20}$ be a fixed nonzero target vector and
set $u=w^\star/\|w^\star\|$. We define the observations by
\[
X_t=R_tu+\xi_t^\perp,\qquad
Y_t=(1+S_t)(X_t^\top w^\star)^2+\varepsilon_t,
\]
where $R_t$ takes the values $-1$ and $1$ with equal probability,
$\xi_t^\perp$ is a standard Gaussian vector projected onto $u^\perp$,
and $\varepsilon_t\sim\mathcal N(0,0.01^2)$. The variables $R_t$,
$\xi_t^\perp$, and $\varepsilon_t$ are mutually independent, independent
across time, and independent of the state process $\{S_t\}$.
We use the non-convex sample loss
\[
f(w;X,Y)=\tfrac14\big((X^\top w)^2-Y\big)^2,\qquad w\in\mathbb R^{20}.
\]
Changing $a$ changes the temporal dependence but leaves the stationary
marginal distribution of $(X_t,Y_t)$ unchanged.

\paragraph{Training and evaluation.}
All runs start from the same Gaussian perturbation of $w^\star$ and
use a constant learning rate $\eta=0.003$, with gradient-norm clipping
at threshold $10$. We evaluate test loss on a fixed set of $20{,}000$
independent observations drawn from the stationary marginal distribution.
To study the effect of dependence, we run ordinary SGD for $100{,}000$
updates with either i.i.d. states or renewal states with
$a\in\{1,0.5,0.25\}$.

To compare sampling strategies, we fix $a=0.5$ and compare ordinary
SGD with consecutive mini-batches of sizes $B\in\{10,50,100,250\}$
and subsampling with gaps $r\in\{10,25,50,100\}$. These comparisons measure progress per parameter update.
A mini-batch update averages $B$ sample gradients from $B$
consecutive observations. Subsampling uses one gradient for every
$r$ stream observations, whereas ordinary SGD uses one observation
and one gradient per update.

\begin{figure}[htbp]
\centering
\includegraphics[width=\linewidth]{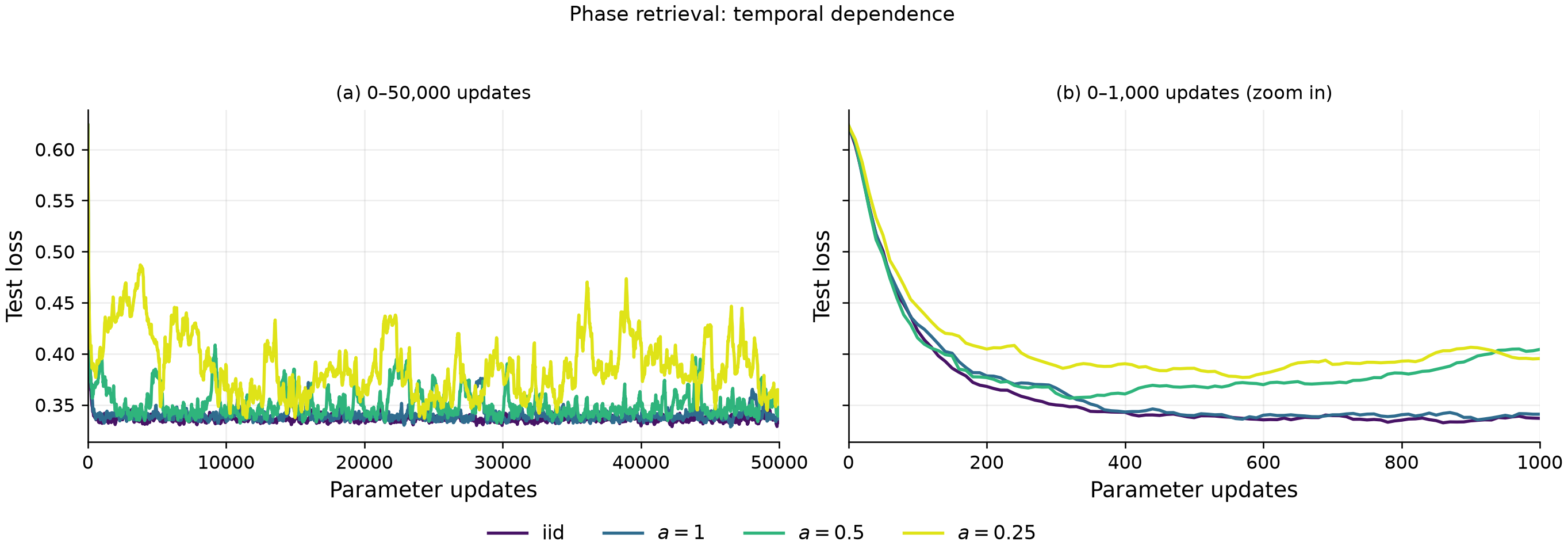}
\caption{Test loss for phase retrieval under different levels of temporal
dependence. Ordinary SGD uses i.i.d. states or renewal states with
$a\in\{1,0.5,0.25\}$, with learning rate $\eta=0.003$ for $100{,}000$
parameter updates. Smaller $a$ makes long periods of persistence more
common.}
\label{fig:exp-syn-dependence}
\end{figure}

\begin{figure}[htbp]
\centering
\includegraphics[width=\linewidth, height=0.3\textheight,   keepaspectratio
]{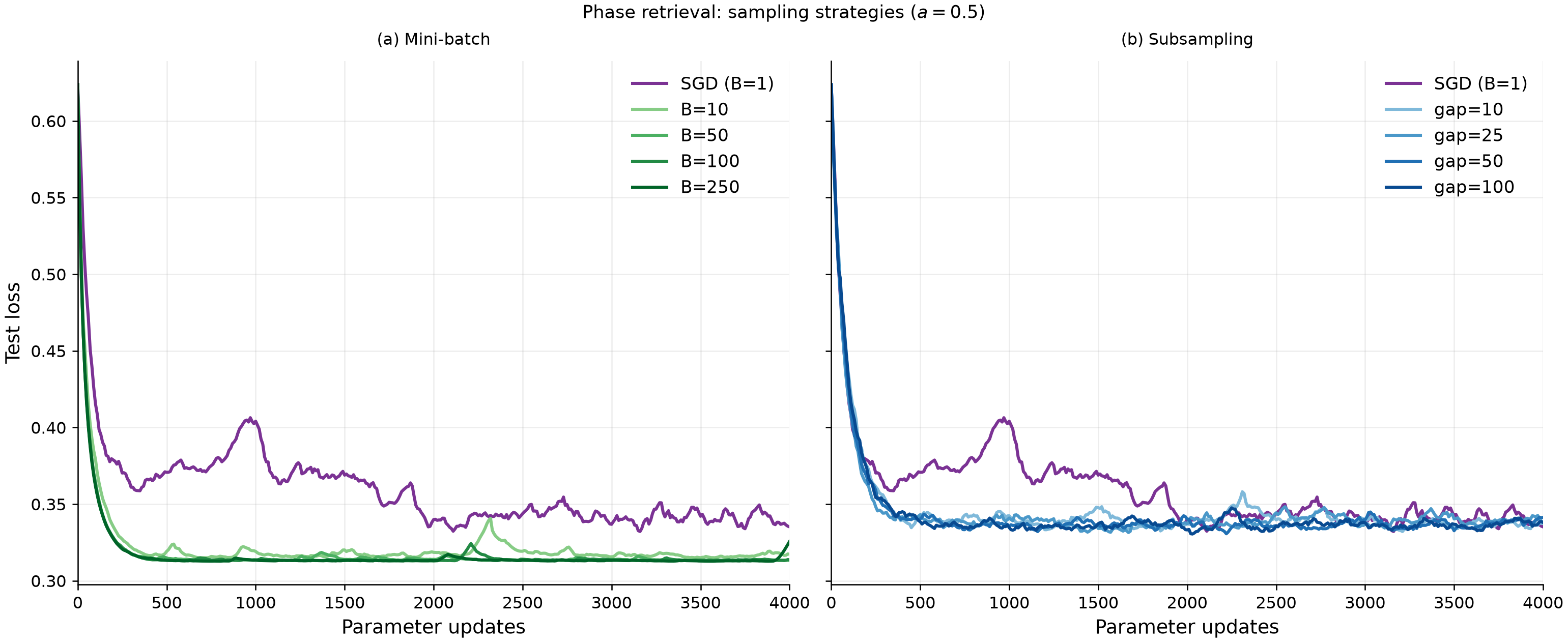}
\caption{Test loss for phase retrieval at $a=0.5$. We compare ordinary
SGD, consecutive mini-batches with $B\in\{10,50,100,250\}$, and
subsampling with gaps $r\in\{10,25,50,100\}$, all with learning rate
$\eta=0.003$. The methods are compared over the same number of
parameter updates and have different observation and gradient-evaluation
costs.}
\label{fig:exp-syn-sampling}
\end{figure}

\paragraph{Results.}
Figure~\ref{fig:exp-syn-dependence} shows larger fluctuations in test
loss under stronger temporal dependence, while the i.i.d. and $a=1$
curves remain close. In Figure~\ref{fig:exp-syn-sampling}, both
mini-batching and subsampling reduce test-loss fluctuations compared
with ordinary SGD. Larger batches and sampling gaps can also yield
lower losses in these runs.

\subsection{Image classification with temporally dependent sampling}
\label{sec:exp-real}

\paragraph{Data generation.}
We next study image classification on SVHN using a data stream with
controlled temporal dependence. A latent class follows a stationary
Markov chain with transition matrix
\[
P_\rho=\rho I+(1-\rho)\one\pi^\top,
\qquad \pi=(1/10,\ldots,1/10).
\]
At each step, the chain retains its current class with probability
$\rho$; otherwise, it draws a class uniformly from the ten classes.
To generate an observation, we choose the image class to equal the
current latent class with probability $0.2$; otherwise, we choose it
uniformly from the ten classes. We then draw an image, with replacement,
from the corresponding SVHN training class and use its class as the
label. This construction preserves the same class-balanced marginal
distribution for every $\rho$, while changing the dependence between
observations. The observation process inherits a geometric mixing
bound from the latent chain.

\paragraph{Training and evaluation.}
We train all parameters of a three-block CNN with channels
$(16,32,64)$, GroupNorm, ReLU, and a classification head. We use
cross-entropy loss and process observations in time order with SGD,
without momentum, weight decay, data augmentation, shuffling, or
gradient clipping. Test loss is evaluated on a fixed, class-balanced
subset of the official test split containing $15{,}950$ images.

\begin{figure}[htbp]
    \centering
    \begin{minipage}[t]{0.48\linewidth}
        \centering
        \includegraphics[width=\linewidth, height=4cm,keepaspectratio]{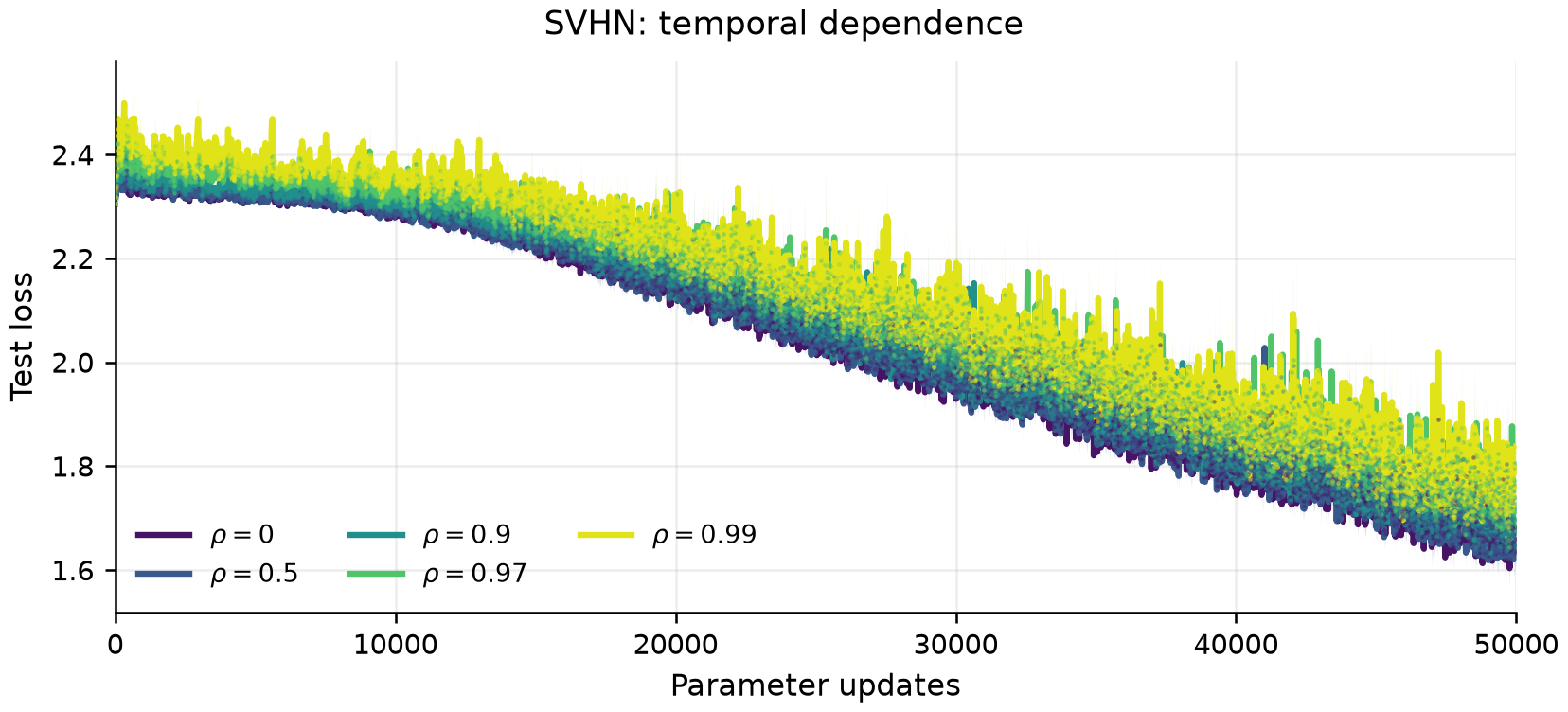}

        \small (a) Different dependence levels.
    \end{minipage}
    \hfill
    \begin{minipage}[t]{0.45\linewidth}
        \centering
        \includegraphics[width=\linewidth]{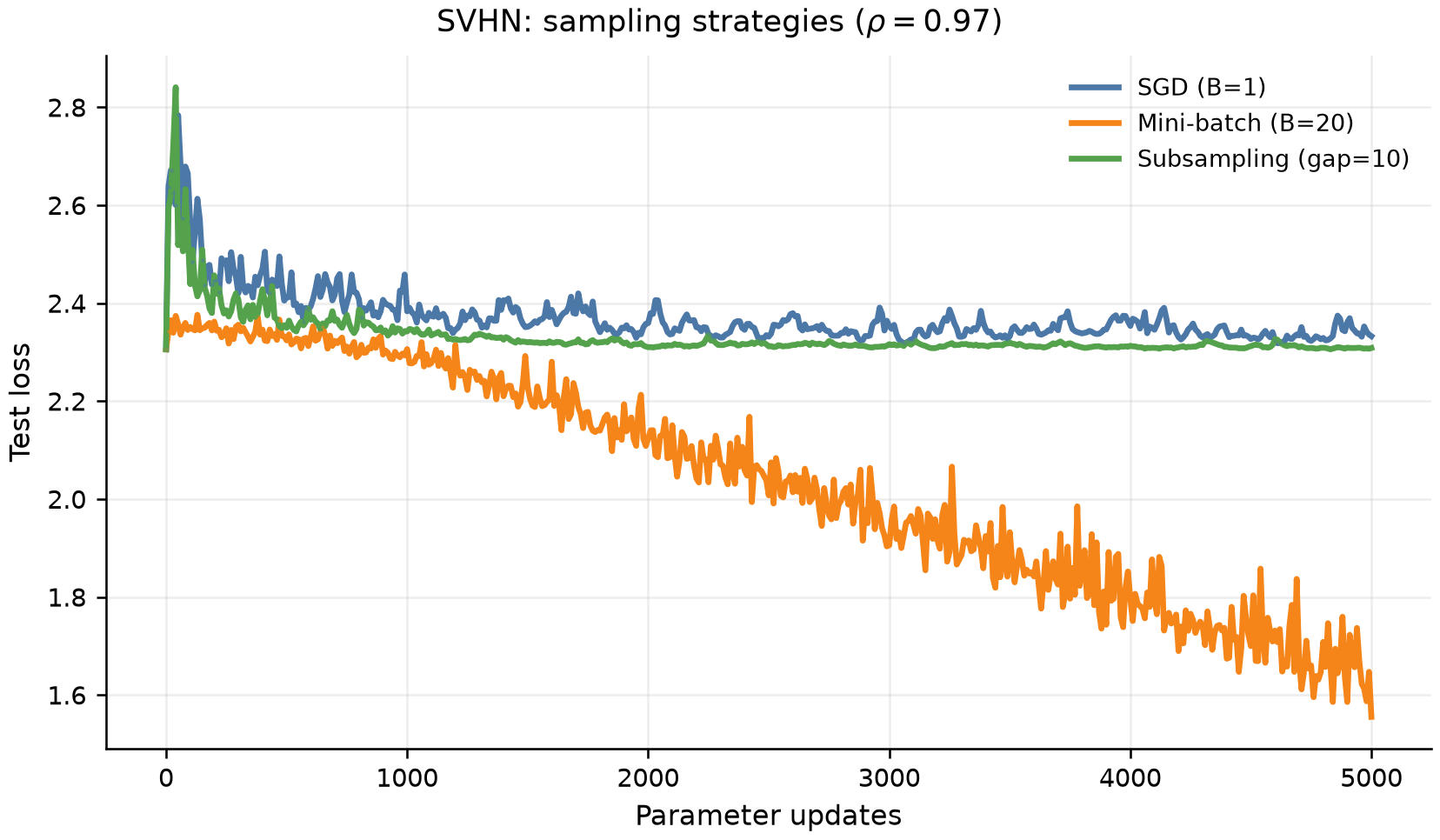}

        \small (b) Sampling strategies at $\rho=0.97$.
    \end{minipage}

    \caption{Test loss for SVHN with temporally dependent sampling.
    (a) Single-sample SGD with $\rho\in\{0,0.5,0.9,0.97,0.99\}$,
    learning rate $\eta=0.003$, and $50{,}000$ parameter updates.
    (b) Single-sample SGD, consecutive mini-batches of size $B=20$,
    and subsampling with gap $10$ at $\rho=0.97$, all with learning
    rate $\eta=0.03$. The sampling comparison uses the same number
    of parameter updates for each method.}
    \label{fig:exp-real}
\end{figure}

\paragraph{Effect of temporal dependence.}
We run single-sample SGD with learning rate $\eta=0.003$ for
$50{,}000$ updates and vary $\rho\in\{0,0.5,0.9,0.97,0.99\}$.
The case $\rho=0$ gives i.i.d. sampling.
In Figure~\ref{fig:exp-real}(a), the run with the strongest dependence
ends at a higher test loss than the i.i.d. run. The intermediate
values of $\rho$ do not produce a monotonic ordering of the curves.

\paragraph{Comparison of sampling strategies.}
We fix $\rho=0.97$ and compare single-sample SGD, consecutive
mini-batches of size $B=20$, and subsampling with a gap of $10$.
All three methods use the same learning rate $\eta=0.03$.
Figure~\ref{fig:exp-real}(b) compares test loss over the same number
of parameter updates. Mini-batch SGD reaches a lower test loss in
this comparison. Each mini-batch update uses $20$ sample-gradient
evaluations, while subsampling uses one gradient for every $10$
stream observations. Thus, the improvement per update comes with
different data and computation costs.

\section{Conclusion}
\label{sec:conclusion} 
We establish last-iterate convergence results for online SGD with dependent data under local gradient domination and loss-dependent noise. Our analysis explains how subsampling and mini-batch sampling control conditional bias and fluctuations, and how these controls help keep the iterates in the region where convergence is guaranteed. For future work, it would be interesting to design a preconditioner in replacement of the sampling methods to overcome the data dependence in delaying the stochastic algorithm's convergence.




\bibliography{references}
\bibliographystyle{tmlr}

\newpage
\appendix
\section*{Contents of the appendix}

The appendix contains the mixing and moment estimates used in the
analysis, a non-convex example satisfying the assumptions, and the
proofs of the convergence results.

\begingroup
\setlength{\parindent}{0pt}
\newcommand{\appendixcontentsentry}[1]{%
  \noindent
  \hyperref[#1]{\textbf{\ref*{#1}}\quad\nameref*{#1}}%
  \nobreak\dotfill\pageref{#1}\par\smallskip
}
\appendixcontentsentry{sec:mixing}
\appendixcontentsentry{rev:joint}
\appendixcontentsentry{app:gradient-descent}
\appendixcontentsentry{app:subsampling-proofs}
\appendixcontentsentry{app:minibatch-proofs}
\endgroup

\bigskip

\section{Verification of noise assumptions and sampling-dependent bounds}
\label{sec:mixing}

The purpose of this section is to derive the inequalities in
Assumption~\ref{assumpt:noise1} from Assumption~\ref{assumpt:noise2},
thereby proving Lemmas~\ref{lem:mixingrate-subsampling} and
\ref{lem:batch-bounds} with explicit sampling-dependent coefficients.
These estimates are then used to establish local convergence under
subsampling and mini-batch sampling in
Appendices~\ref{app:subsampling-proofs} and \ref{app:minibatch-proofs},
respectively. We also provide an example to verify Assumption~\ref{assumpt:noise2}
in Section~\ref{app:finite-training-noise}.

\subsection{Conditional total-variation and moment estimates}
\label{appDmix:preliminaries}

Recall the decomposition from Section~\ref{sec:sg-decomposition}:
\[
 b_t=\mathbb E_t[G_t]-\nabla F(\theta_t),\qquad
 \varepsilon_t=G_t-\mathbb E_t[G_t],\qquad
 \mathbb E_t[\cdot]=\mathbb E[\cdot\mid\mathcal F_t],
\]

Let $\mathcal H_m:=\sigma(\xi_1,\ldots,\xi_m)$ be the raw-data history,
with trivial $\mathcal H_0$. Throughout this verification, $\theta_0$ and
all sampling schedules are deterministic. Moreover, recall the Definition~\ref{def:raw-mixing}, and
\begin{equation}
\label{noise:phi-convention}
    \phi_\xi(k):=
    \sup_{\substack{m\geq0,\ A\in\mathcal H_m\\\mathbb P(A)>0}}
    2d_{\mathrm{TV}}\bigl(
      \mathbb P(\xi_{m+k}\in\cdot\mid A),\pi
    \bigr),
    \qquad
    d_{\mathrm{TV}}(\mu,\nu):=\sup_{C\subseteq \mathcal X}|\mu(C)-\nu(C)|,
\end{equation}
with a standard Borel
state space $\mathcal X$ and marginal law $\pi$.
\paragraph{Conditional probability kernels.}
Consider $\mathcal G\subseteq\mathcal H_n$ and $k\ge1$, and let
\[
 Q(\omega,\cdot)
 :=\mathcal L(\xi_{n+k}\mid\mathcal G)(\omega,\cdot)
\]
be a regular conditional law. Such kernels are available for the
standard Borel observations and the histories considered here.
We claim that
\begin{equation}
 2d_{\mathrm{TV}}\bigl(Q(\omega,\cdot),\pi\bigr)
 \le\phi_\xi(k)
 \quad\text{almost surely}.
 \label{eq:appDmix:conditional-tv}
\end{equation}
Indeed, for every fixed measurable set $D\subseteq\mathcal X$
and $A\in\mathcal G$ with $\mathbb P(A)>0$,
\[
 \left|
 \frac{1}{\mathbb P(A)}
 \int_A\bigl(Q(\omega,D)-\pi(D)\bigr)\,
                         \mathbb P(d\omega)
 \right|
 =
 |\mathbb P(\xi_{n+k}\in D\mid A)-\pi(D)|
 \le\frac{\phi_\xi(k)}2.
\]
If $Q(\cdot,D)-\pi(D)>\phi_\xi(k)/2$ on a set of positive
probability, then for some integer $m\ge1$ the event
\[
 A_m:=
 \left\{
 Q(\cdot,D)-\pi(D)>
       \frac{\phi_\xi(k)}2+\frac1m
 \right\}\in\mathcal G
\]
would have positive probability, contradicting the preceding
bound. Applying the same argument to the negative part gives
\[
 |Q(\omega,D)-\pi(D)|
 \le\frac{\phi_\xi(k)}2
 \quad\text{almost surely}.
\]
Because $\mathcal X$ is a standard Borel state space, one can first take $D$
in a countable generating algebra and remove a single null set.
For each remaining $\omega$, approximation by this algebra with
respect to the finite measure $Q(\omega,\cdot)+\pi$ extends the
bound to every measurable $D$. Taking the supremum over $D$
proves (\ref{eq:appDmix:conditional-tv}).

When $n=0$ and $\mathcal G$ is trivial, the conditional law is
exactly $\pi$ by stationarity, so the same bound is immediate.

\paragraph{An $L^p$ estimate with explicit constants.} We would like to justify the necessity of Assumption~\ref{assumpt:noise2}, which will also be used in later proofs of Lemmas~\ref{lem:mixingrate-subsampling} and
\ref{lem:batch-bounds}. 
Let $\mu$ and $\nu$ be probability measures on $\mathcal X$,
and let $h:\mathcal X\to\mathbb R^d$ be measurable with finite
$p$-moments under both measures, where $p>1$. For the signed
measure $\lambda:=\mu-\nu$, its variation measure satisfies
\[
 |\lambda|\le\mu+\nu,
 \qquad
 |\lambda|(\mathcal X)
       =2d_{\mathrm{TV}}(\mu,\nu).
\]
The triangle inequality for the vector integral and
H\"older's inequality with respect to $|\lambda|$ therefore give
\begin{equation}
\begin{aligned}
 \left\|\int h\,d\mu-\int h\,d\nu\right\|
 &\le\int\|h\|\,d|\lambda|
\le
 \left(\int\|h\|^p\,d|\lambda|\right)^{1/p}
 |\lambda|(\mathcal X)^{1-1/p}
\\
 &\le
 \left(
   \int\|h\|^p\,d\mu+\int\|h\|^p\,d\nu
 \right)^{1/p}
 \bigl(2d_{\mathrm{TV}}(\mu,\nu)\bigr)^{1-1/p}.
 \label{eq:appDmix:measure-holder}
\end{aligned}
\end{equation}
If $\mu=\nu$, the difference of the integrals is zero and the
same inequality holds.

In particular, suppose that $h(\omega,z)$ is a
$\mathcal G\otimes\mathcal B(\mathcal X)$-measurable random
function. Applying (\ref{eq:appDmix:measure-holder}) separately
for almost every $\omega$, with $\mu=Q(\omega,\cdot)$ and
$\nu=\pi$, proves
\begin{align}
 &\left\|
 \mathbb E[h(\cdot,\xi_{n+k})\mid\mathcal G]
       -\int h(\cdot,z)\,\pi(dz)
 \right\|
 \notag\\
 &\quad\le
 \phi_\xi(k)^{1-1/p}
 \left(
 \mathbb E[
     \|h(\cdot,\xi_{n+k})\|^p\mid\mathcal G]
       +\int\|h(\cdot,z)\|^p\,\pi(dz)
 \right)^{1/p}.
 \label{eq:appDmix:conditional-holder}
\end{align}
The realized past-dependent function $h(\omega,\cdot)$ is held
fixed inside each integral. Thus
(\ref{eq:appDmix:conditional-holder}) does not require the
parameter appearing in $h$ to be independent of the observations.

For each update $t$, define
\begin{equation}
 R_t(z):=\one_{\Omega_t}
       \bigl(\nabla f(\theta_t;z)-\nabla F(\theta_t)\bigr),
 \quad
 \mathcal M_t:=
 \bigl(\sigma K_pF(\theta_t)\one_{\Omega_t}\bigr)^{1/2}.
 \label{eq:appDmix:localized-residual}
\end{equation}
The random function $R_t$ and 
$\mathcal M_t$ are $\mathcal F_t$-measurable with respect to
the past samples. The stationary consistency identity~$ \int\nabla f(\theta;z)\,\pi(dz)=\nabla F(\theta)$ for all $\theta\in\U$
implies that
\begin{equation}
 \int R_t(z)\,\pi(dz)=0
 \quad\text{almost surely}.
 \label{eq:appDmix:stationary-centering}
\end{equation}
Moreover, since $\Omega_t\in\mathcal F_t$, Assumption~\ref{assumpt:noise2}
implies that, for every observation index $i$ queried at update $t$,
\begin{equation}
 \mathbb E_t[\|R_t(\xi_i)\|^p]+\int\|R_t(z)\|^p\,\pi(dz)
 \le\mathcal M_t^p
 \quad\text{almost surely}.
 \label{eq:appDmix:localized-moment}
\end{equation}

For every $1\le q\le p$, conditional H\"older's inequality
also yields
\begin{equation}
 \bigl(\mathbb E_t[\|R_t(\xi_i)\|^q]\bigr)^{1/q}
 \le
 \bigl(\mathbb E_t[\|R_t(\xi_i)\|^p]\bigr)^{1/p}
 \le\mathcal M_t.
 \label{eq:appDmix:lower-moments}
\end{equation}
These estimates include the event
$\{F(\theta_t)=0\}\cap\Omega_t$: on this event, all the
relevant conditional moments vanish. No normalization by
$F(\theta_t)$ is needed, and all residuals are zero outside
$\Omega_t$. Therefore, no $p$-th moment assumption after an exit is needed.

If integrability is needed to invoke a conditional-expectation
identity, one may first multiply the residuals by
$\one_{\{\mathcal M_t\le N\}}\in\mathcal F_t$ and then
let $N\uparrow\infty$, then the resulting estimates stay unchanged.

\subsection{Proof of Lemma~\ref{lem:mixingrate-subsampling}}
\label{appDmix:proof-lemma31}

\begin{proof}
Recall the subsampling scheme with
\[
 s_0=0,\qquad s_{t+1}=s_t+r_t,\qquad
 G_t=\nabla f(\theta_t;\xi_{s_{t+1}}),\qquad
 \mathcal F_t=
 \sigma(\theta_0,\xi_{s_1},\ldots,\xi_{s_t}).
\]
Since $\theta_0$ is deterministic,
$\mathcal F_t\subseteq\mathcal H_{s_t}$.
Thus the next observation $\xi_{s_{t+1}}$ is separated from
the chronological history at $s_t$ by exactly $r_t$ 
time steps. For the bias estimate below, write $X_t:=R_t(\xi_{s_{t+1}})$.
Using $\Omega_t\in\mathcal F_t$ and the definitions of $b_t$
and $\varepsilon_t$, we obtain the exact identities
\begin{equation}
 \mathbb E_t[R_t(\xi_{s_{t+1}})]=b_t\one_{\Omega_t},
 \qquad
R_t(\xi_{s_{t+1}})-\mathbb E_t[R_t(\xi_{s_{t+1}})]
       =\varepsilon_t\one_{\Omega_t}.
 \label{eq:appDmix:subsample-identities}
\end{equation}

\noindent
For the conditional bias, we 
apply (\ref{eq:appDmix:conditional-holder}) with
$
 \mathcal G=\mathcal F_t,~
 m=s_t,~ k=r_t,~ h=R_t
$.
With the stationary integral  (\ref{eq:appDmix:stationary-centering}), we obtain that
\begin{align}
 \|b_t\|\one_{\Omega_t}
 &=\|\mathbb E_t[X_t]\|
 \le
 \phi_\xi(r_t)^{1-1/p}
 \Bigl(\mathbb E_t[\|X_t\|^p]+\int\|R_t(z)\|^p\,\pi(dz)\Bigr)^{1/p}
 \notag\\
 &\le\mathcal M_t\phi_\xi(r_t)^{1-1/p}.
 \label{eq:appDmix:subsample-bias-root}
\end{align}
Squaring and substituting the definition of $\mathcal M_t$
gives
\begin{equation}
 \|b_t\|^2\one_{\Omega_t}
 \le
 \sigma K_p\phi_\xi(r_t)^{2-2/p}
       F(\theta_t)\one_{\Omega_t}.
 \label{eq:appDmix:subsample-bias}
\end{equation}
For $t=0$, the same conclusion also follows directly from
stationarity and deterministic initialization, which give
$b_0=0$ on $\Omega_0$.

\medskip
\noindent
For the centered conditional fluctuation, 
the conditional second-moment identity and
(\ref{eq:appDmix:subsample-identities}) imply
\begin{align}
 \mathbb E_t[\|\varepsilon_t\|^2]\one_{\Omega_t}
 &=\mathbb E_t[
       \|R_t(\xi_{s_{t+1}})-\mathbb E_t[R_t(\xi_{s_{t+1}})]\|^2]
 \notag\\
 &=\mathbb E_t[\|R_t(\xi_{s_{t+1}})\|^2]
       -\|\mathbb E_t[R_t(\xi_{s_{t+1}})]\|^2
 \notag\\
 &\le\mathbb E_t[\|R_t(\xi_{s_{t+1}})\|^2]
 \notag\\
 &\le
 \bigl(\mathbb E_t[\|R_t(\xi_{s_{t+1}})\|^p]\bigr)^{2/p}
 \le\mathcal M_t^2
 =\sigma K_pF(\theta_t)\one_{\Omega_t}.
 \label{eq:appDmix:subsample-variance}
\end{align}
The passage from the second moment to the $p$-th moment
uses $p\ge2$.

Combining (\ref{eq:appDmix:subsample-bias}) and
(\ref{eq:appDmix:subsample-variance}), we have verified Assumption~\ref{assumpt:noise1} with coefficients
\begin{equation}
 \kappa_t^2=K_p\phi_\xi(r_t)^{2-2/p},
 \qquad v_t=K_p.
 \label{eq:appDmix:subsample-coefficients}
\end{equation}

\end{proof}

\subsection{Proof of Lemma~\ref{lem:batch-bounds}}
\label{appDmix:proof-lemma41}

\begin{proof}
Recall the consecutive mini-batch sampling scheme with
\[
 S_t=\sum_{s=0}^{t-1}B_s,\qquad
 G_t=\frac1{B_t}\sum_{j=1}^{B_t}
          \nabla f(\theta_t;\xi_{S_t+j}),\qquad
 \mathcal F_t=
 \sigma(\theta_0,\xi_1,\ldots,\xi_{S_t}).
\]
Since $\theta_0$ is deterministic,
$\mathcal F_t=\mathcal H_{S_t}$.
For a fixed update $t$, we define the localized residuals
\[
 X_{t,j}:=R_t(\xi_{S_t+j}),\qquad
 1\le j\le B_t,
 \qquad
 \overline X_t:=
       \frac1{B_t}\sum_{j=1}^{B_t}X_{t,j}.
\]
Then
\begin{equation}
 \mathbb E_t[\overline X_t]
       =b_t\one_{\Omega_t},
 \qquad
 \overline X_t-\mathbb E_t[\overline X_t]
       =\varepsilon_t\one_{\Omega_t},
 \label{eq:appDmix:batch-identities}
\end{equation}
and Assumption~\ref{assumpt:noise2} gives that,  for every $1\le j\le B_t$,
\begin{equation}
 \mathbb E_t[\|X_{t,j}\|^p]+\int\|R_t(z)\|^p\,\pi(dz)
 \le\mathcal M_t^p.
 \label{eq:appDmix:batch-moments}
\end{equation}

\noindent
For the conditional bias, we consider the $j$-th observation in the batch $B_t$, and apply
(\ref{eq:appDmix:conditional-holder}) with
$\mathcal G=\mathcal F_t=\mathcal H_{S_t},~
 m=S_t,~ k=j,~ h=R_t$.
Using (\ref{eq:appDmix:stationary-centering}) and
(\ref{eq:appDmix:batch-moments}), we obtain that
\begin{equation}
 \|\mathbb E_t[X_{t,j}]\|
 \le
 \phi_\xi(j)^{1-1/p}
 \Bigl(\mathbb E_t[\|X_{t,j}\|^p]+\int\|R_t(z)\|^p\,\pi(dz)\Bigr)^{1/p}
 \le\mathcal M_t\phi_\xi(j)^{1-1/p}.
 \label{eq:appDmix:batch-single-bias}
\end{equation}
Therefore, by the triangle inequality,
\begin{equation}
 \|b_t\|\one_{\Omega_t}
 =
 \left\|
 \frac1{B_t}\sum_{j=1}^{B_t}\mathbb E_t[X_{t,j}]
 \right\|\le
 \frac1{B_t}\sum_{j=1}^{B_t}
       \|\mathbb E_t[X_{t,j}]\|
 \le
 \frac{\mathcal M_t}{B_t}
       \sum_{j=1}^{B_t}\phi_\xi(j)^{1-1/p},
 \label{eq:appDmix:batch-bias-root}
\end{equation}
which yields
\begin{equation}
 \|b_t\|^2\one_{\Omega_t}
 \le
 \sigma K_pF(\theta_t)\one_{\Omega_t}
 \left[
   \frac1{B_t}\sum_{j=1}^{B_t}\phi_\xi(j)^{1-1/p}
 \right]^2.
 \label{eq:appDmix:batch-bias}
\end{equation}
In this bias estimate, the lag $j$ is the
distance of the $j$-th observation from the history
available before the batch, not merely the distance of
the first observation from that history.

\medskip
\noindent
The estimate for the centered conditional fluctuation is more complicated for the mini-batch sampling, because estimating for $\overline X_t$, we need to consider the diagonal and off-diagonal moment bounds separately. 

In terms of \textit{diagonal} moment bounds, 
By $p\ge2$ and (\ref{eq:appDmix:batch-moments}),
\begin{equation}
 \mathbb E_t[\|X_{t,j}\|^2]
 \le
 \bigl(\mathbb E_t[\|X_{t,j}\|^p]\bigr)^{2/p}
 \le\mathcal M_t^2,
 \qquad \text{for }~1\le j\le B_t.
 \label{eq:appDmix:batch-diagonal}
\end{equation}

\medskip
\noindent
In terms of the \textit{off-diagonal} conditional cross moments, we 
fix $1\le i<j\le B_t$, and set
\[
 \mathcal H_{t,i}:=\mathcal H_{S_t+i},\qquad
 A_{t,i,j}:=
 \mathbb E[\|X_{t,j}\|^p\mid\mathcal H_{t,i}].
\]
We have $\mathcal F_t\subseteq\mathcal H_{t,i}$, and both
$X_{t,i}$ and the random function $R_t$ are measurable
with respect to this intermediate history. For simplicity, we now write $m_{t,p} = \int\|R_t(z)\|^p\,\pi(dz)$. The observation
$\xi_{S_t+j}$ is $j-i$ time steps ahead of
$\mathcal H_{t,i}$. Thus
(\ref{eq:appDmix:conditional-holder}), applied at
chronological time $S_t+i$, gives
\begin{equation}
 \left\|
 \mathbb E[X_{t,j}\mid\mathcal H_{t,i}]
 \right\|
 \le
 \phi_\xi(j-i)^{1-1/p}
       (A_{t,i,j}+m_{t,p})^{1/p}.
 \label{eq:appDmix:intermediate-bias}
\end{equation}
Here the comparison integral is still zero by
(\ref{eq:appDmix:stationary-centering}), because
$\theta_t$ remains fixed while the batch is formed.

It is important to point out that Assumption~\ref{assumpt:noise2} does not assert
$A_{t,i,j}+m_{t,p}\le\mathcal M_t^p$ point-wisely under this
larger history. We do not use such a bound. Instead,
the tower property gives exactly
\begin{equation}
 \mathbb E_t[A_{t,i,j}+m_{t,p}]
 =
 \mathbb E_t[\|X_{t,j}\|^p]+m_{t,p}
 \le\mathcal M_t^p.
 \label{eq:appDmix:intermediate-tower}
\end{equation}
Let $q:=p/(p-1)$. Then $1/p+1/q=1$, and
$1<q\le p$ because $p\ge2$. Conditional H\"older's
inequality and (\ref{eq:appDmix:lower-moments}) imply
\begin{equation}
\begin{aligned}
 \left|
 \mathbb E_t\langle X_{t,i},X_{t,j}\rangle
 \right|
 &=
 \left|
 \mathbb E_t\left[
   \left\langle
     X_{t,i},
     \mathbb E[X_{t,j}\mid\mathcal H_{t,i}]
   \right\rangle
 \right]
 \right|\\
 &\le
 \mathbb E_t\left[
   \|X_{t,i}\|
   \left\|
   \mathbb E[X_{t,j}\mid\mathcal H_{t,i}]
   \right\|
 \right]
\\
 &\le
 \phi_\xi(j-i)^{1-1/p}
 \mathbb E_t\left[
   \|X_{t,i}\|(A_{t,i,j}+m_{t,p})^{1/p}
 \right]
\\
 &\le
 \phi_\xi(j-i)^{1-1/p}
 \bigl(\mathbb E_t[\|X_{t,i}\|^q]\bigr)^{1/q}
 \bigl(\mathbb E_t[A_{t,i,j}+m_{t,p}]\bigr)^{1/p}
\\
 &\le
 \phi_\xi(j-i)^{1-1/p}
 \bigl(\mathbb E_t[\|X_{t,i}\|^p]\bigr)^{1/p}
 \bigl(\mathbb E_t[\|X_{t,j}\|^p]+m_{t,p}\bigr)^{1/p}
 \\
 &\le
 \mathcal M_t^2\phi_\xi(j-i)^{1-1/p}.
 \label{eq:appDmix:cross-moment}
\end{aligned}
\end{equation}
This proves the required off-diagonal bound using only
the moments conditioned on $\mathcal F_t$ in
Assumption~\ref{assumpt:noise2}.

\medskip
\noindent
Combining the two bounds (\ref{eq:appDmix:batch-diagonal}) and
(\ref{eq:appDmix:cross-moment}), we are able to estimate the centered conditional fluctuation now. 
By (\ref{eq:appDmix:batch-identities}), we have 
\begin{equation}
\begin{aligned}
 \mathbb E_t[\|\varepsilon_t\|^2]\one_{\Omega_t}
 &=
 \mathbb E_t\left[
   \|\overline X_t-\mathbb E_t[\overline X_t]\|^2
 \right]=
 \mathbb E_t[\|\overline X_t\|^2]
       -\|\mathbb E_t[\overline X_t]\|^2
 \\
 &\le
 \mathbb E_t[\|\overline X_t\|^2]
=
 \frac1{B_t^2}\sum_{j=1}^{B_t}
       \mathbb E_t[\|X_{t,j}\|^2]
 +
 \frac2{B_t^2}\sum_{1\le i<j\le B_t}
       \mathbb E_t\langle X_{t,i},X_{t,j}\rangle
\\
 &\le
 \frac{\mathcal M_t^2}{B_t}
 +
 \frac{2\mathcal M_t^2}{B_t^2}
       \sum_{1\le i<j\le B_t}
          \phi_\xi(j-i)^{1-1/p}.
 \label{eq:appDmix:batch-variance-expansion}
\end{aligned}
\end{equation}
There is no assertion that the individual residuals
$X_{t,j}$ have conditional mean zero. The subtraction
of the squared batch mean is nonnegative, so bounding
the uncentered second moment of $\overline X_t$ suffices.

For each lag $k\in\{1,\ldots,B_t-1\}$, there are exactly
$B_t-k$ pairs $(i,j)$ with $1\le i<j\le B_t$ and
$j-i=k$. Consequently,
\begin{equation}
 \sum_{1\le i<j\le B_t}\phi_\xi(j-i)^{1-1/p}
 =
 \sum_{k=1}^{B_t-1}(B_t-k)\phi_\xi(k)^{1-1/p}.
 \label{eq:appDmix:lag-count}
\end{equation}
Substituting this identity and the definition of
$\mathcal M_t$ into
(\ref{eq:appDmix:batch-variance-expansion}) gives
\begin{align}
 \mathbb E_t[\|\varepsilon_t\|^2]\one_{\Omega_t}
 &\le
 \sigma F(\theta_t)\one_{\Omega_t}
 \left[
   \frac{K_p}{B_t}
   +
   \frac{2K_p}{B_t^2}
   \sum_{k=1}^{B_t-1}
       (B_t-k)\phi_\xi(k)^{1-1/p}
 \right].
 \label{eq:appDmix:batch-variance}
\end{align}
Therefore, Assumption~\ref{assumpt:noise1} holds with coefficients
\begin{equation}
 \begin{aligned}
 \kappa_t^2
 &=
 K_p\left[
   \frac1{B_t}\sum_{k=1}^{B_t}\phi_\xi(k)^{1-1/p}
 \right]^2,
 \\
 v_t
 &=
 \frac{K_p}{B_t}
 +
 \frac{2K_p}{B_t^2}
 \sum_{k=1}^{B_t-1}
       (B_t-k)\phi_\xi(k)^{1-1/p}.
 \end{aligned}
 \label{eq:appDmix:batch-coefficients}
\end{equation}
If $B_t=1$, the off-diagonal sum is empty and the
formulas reduce to
$\kappa_t^2=K_p\phi_\xi(1)^{2-2/p}$ and $v_t=K_p$.
The proof is pointwise in the update index $t$, so it
applies to both fixed and time-dependent deterministic
batch sizes.
\end{proof}

\subsection{A verification of Assumption \ref{assumpt:noise2}}
\label{app:finite-training-noise}
We give a sufficient condition for Assumption~\ref{assumpt:noise2}
when the objective is a weighted average of squared losses over a finite
training set. A bound on the parameter Jacobian of each residual
controls its sample gradient by
$\sqrt{F(\theta)}$. Since this bound holds for every training sample,
it controls both the conditional moment and the stationary moment in
\eqref{noise:direct-conditional-p}.

We use $z$ for a training-sample label, $m$ for a raw observation index,
and $t$ for an SGD update. The notation $\theta_t$, $\mathcal F_t$,
$\mathbb E_t$, and $\Omega_t$ is the same as in
Section~\ref{sec:sg-decomposition}.

\begin{proposition}
\label{prop:finite-training-noise}
Let $\{\xi_m\}_{m\ge1}$ be a stationary process taking values in
$\mathcal X=\{1,\ldots,N\}$, with marginal probabilities
$\pi_z>0$ satisfying $\sum_{z=1}^N\pi_z=1$. 
For each $z$, suppose that the corresponding map
$r_z:\mathbb R^d\to\mathbb R^{q_z}$ is differentiable and has
continuous derivatives on an open neighborhood of $\U$.
Let $D r_z(\theta)$ denote its Jacobian with respect to $\theta$.
Assume that for each $z$, there exists $M_z>0$ such that
\[
 \|D r_z(\theta)\|_2\le M_z<\infty
 \quad\text{for all }\theta\in\U_0.
\]
We consider the squared-loss function
\[
 F(\theta)=\sum_{z=1}^N\pi_z f(\theta;z), \qquad\text{with}\quad f(\theta;z)=\frac12\|r_z(\theta)\|^2.
\]
Then regarding $F$ and $f$, let $C_{\mathrm{data}}:= \max_{1\leq z\leq N}M_z\sqrt{\frac{2}{\pi_z}}$, Assumption~\ref{assumpt:noise2} holds with every finite $p\ge2$ and
every fixed $\sigma>0$, whenever constants satisfy
\begin{equation}
 \sigma K_p\ge 2^{2/p+2 }C_{\mathrm{data}}^2.
 \label{eq:finite-training-Kp}
\end{equation}
\end{proposition}

\begin{proof}
First of all, differentiating the finite sum gives
\begin{equation}\label{eqn:dec11}
 \sum_{z=1}^N\pi_z\nabla f(\theta;z)=\nabla F(\theta),
 \qquad \theta\in\U.
\end{equation}
This is the stationary consistency identity in
Assumption~\ref{assumpt:noise2}.

Next, since each sample loss is nonnegative, 
$\pi_z f(\theta;z)\le F(\theta)$. The chain rule therefore gives,
for every $z$ and every $\theta\in\U_0$,
\[
 \begin{aligned}
 \|\nabla f(\theta;z)\|
 &=\|D r_z(\theta)^\top r_z(\theta)\|\\
 &\le M_z\sqrt{2f(\theta;z)}
 \le M_z\sqrt{\frac{2}{\pi_z}}\sqrt{F(\theta)}
 \le C_{\mathrm{data}}\sqrt{F(\theta)}.
 \end{aligned}
\]
Similarly, by \ref{eqn:dec11}, 
\begin{equation*}
    \|\nabla F(\theta)\|= \Big\|\sum_{z=1}^N\pi_z\nabla f(\theta;z)\Big\|\leq \max_{z}\|\nabla f(\theta;z)\|\leq C_{\mathrm{data}}\sqrt{F(\theta)}.
\end{equation*} 
The triangle inequality then yields
\begin{equation}
 \|\nabla f(\theta;z)-\nabla F(\theta)\|
 \le 2C_{\mathrm{data}}\sqrt{F(\theta)},
 \qquad z\in\mathcal X,\quad\theta\in\U_0.
 \label{eq:finite-training-envelope}
\end{equation}

Finally, fix an update $t$ and any observation index $m$ used in
that update. On $\Omega_t$, we have $\theta_t\in\U_0$.
Both $\theta_t$ and $\Omega_t$ are $\mathcal F_t$-measurable, so the
right-hand side of \eqref{eq:finite-training-envelope}, evaluated at
$\theta_t$, is fixed when conditioning on $\mathcal F_t$.
Because the estimate holds for every possible value of $\xi_m$,
both moments below are at most
$(2C_{\mathrm{data}})^pF(\theta_t)^{p/2}$. Thus, on
$\Omega_t$,
\begin{align*}
 &\Bigg(
 \mathbb E_t\!\left[
   \|\nabla f(\theta_t;\xi_m)-\nabla F(\theta_t)\|^p
 \right]
 +\sum_{z=1}^N\pi_z
   \|\nabla f(\theta_t;z)-\nabla F(\theta_t)\|^p
 \Bigg)^{2/p}\\
 &\qquad\le
 \bigl(2(2C_{\mathrm{data}})^pF(\theta_t)^{p/2}\bigr)^{2/p}
 =2^{2/p+2}C_{\mathrm{data}}^2F(\theta_t).
\end{align*}
 This proves \eqref{noise:direct-conditional-p} when $\sigma K_p\ge 2^{2/p+2 }C_{\mathrm{data}}^2$.
The argument also covers $F(\theta_t)=0$.
\end{proof}

For a smooth predictor $h_\theta$, the residual map takes the form
$r_z(\theta)=h_\theta(x_z)-y_z$. Continuity of the parameter Jacobians,
compactness of $\U_0$, and finiteness of the training set provide the
constants $M_z$. The stated proposition above  therefore gives a direct way to
verify the conditional moment assumption for squared-loss learning.


\section{A non-convex example satisfying the joint assumptions}
\label{rev:joint}

We give a matrix-sensing example that satisfies the local geometric
conditions in Assumption~\ref{ass:geometry} and the conditional noise
bounds in Assumptions~\ref{assumpt:noise1}--\ref{assumpt:noise2}.
The observations follow a stationary Markov chain, so the example also
includes temporal dependence. We focus on verifying the assumptions;
the sampling and initialization conditions are discussed briefly at the end. Throughout this section, $\|\cdot\|_F$ denotes the Frobenius norm.

\subsection{The matrix-sensing loss}
\label{rj:sec:sensing}

Let $\theta\in\mathbb R^{2\times2}$ be the parameter matrix. 
We recover the target matrix $Y$ through the factorization
$\theta\theta^\top$. Consider 4 unit direction vectors
\[
 a_1=\begin{pmatrix}1\\0\end{pmatrix},\quad
 a_2=\begin{pmatrix}0\\1\end{pmatrix},\quad
 a_3=\frac1{\sqrt2}\begin{pmatrix}1\\1\end{pmatrix},\quad
 a_4=\frac1{\sqrt2}\begin{pmatrix}1\\-1\end{pmatrix}.
\]
We set $$A_z=a_za_z^\top,\quad, \text{and}\quad E_\theta=\theta\theta^\top-Y,$$
and observed values are $a_z^\top Y a_z=1$ for every
$z\in\{1,2,3,4\}$.

To also satisfy the global smoothness hypothesis of
Lemma~\ref{lem:gradient_upbd}, we choose a smooth Heaviside function
$\chi:\mathbb R\to[0,1]$ which is equal to one on $(-\infty,3]$ and
zero on $[4,\infty)$. We define the loss
\[
 F(\theta)=\frac14\sum_{z=1}^4f(\theta;z),\qquad \text{with}\quad  f(\theta;z)=\frac14\chi(\|\theta\|_F^2)
                 \langle A_z,E_\theta\rangle^2.
\]
These losses are nonnegative, smooth, and compactly supported, so
$\nabla F$ is globally Lipschitz. The cutoff equals $1$ on a
neighborhood of all the local sets stated below. Thus the objective
function is exactly the usual least-squares matrix-sensing loss. 

\subsection{Local geometry and non-convexity}
\label{rj:sec:geometry}
Let us define local compact sets
\[
 \mathcal V_r=\{\theta:\|E_\theta\|_F\le r\},\qquad
 \U_0=\mathcal V_{1/8},\quad
 \U=\mathcal V_{1/4},\quad
 \U_1=\mathcal V_{1/2}.
\]
Note that
$\|\theta\|_F^2\le2+\sqrt2r$ on $\mathcal V_r$.
In particular, $\|\theta\|_F^2\le2+\sqrt2/2<3$ on $\U_1$,
so the cutoff has no effect on the loss or its derivatives there. We introduce the sensing operator $\mathcal M$ on symmetic matrices $H$,
\[
 \mathcal M H: =\frac14\sum_{z=1}^4\langle A_z,H\rangle A_z.
\]
Then, on $\U_1$, differentiation with respect to $\theta$ gives
\begin{equation}\label{rj:eq:sensinggrad}
 \nabla F(\theta)=(\mathcal M E_\theta)\theta=\frac{1}{4}\sum_{z=1}^4 \langle A_z, E_\theta \rangle A_z\theta,
\end{equation}
and since $F(\theta)
 =\frac1{16}\|E_\theta\|_F^2
  +\frac1{32}\bigl(\operatorname{tr}E_\theta\bigr)^2$, we have
\begin{equation}\label{rj:eq:M}
 \frac1{16}\|E_\theta\|_F^2
 \le F(\theta)\le\frac18\|E_\theta\|_F^2.
\end{equation}
Consequently, the zero loss exists when $\theta\theta^\top=Y$.

Because $E_{\theta_1}-E_{\theta_2}=(\theta_1-\theta_2)\theta_1^\top
+\theta_2(\theta_1-\theta_2)^\top$, for $0<a<b$, we have
\[
 \operatorname{dist}(\mathcal V_a,\mathcal V_b^c)
 \ge\frac{b-a}{\sqrt{1+a}+\sqrt{1+b}}.
\]
Hence for Assumption~\ref{ass:geometry},
\begin{equation}\label{rj:eq:distances}
 d_0>\frac1{32},\qquad d_1>\frac1{16}.
\end{equation}
Bounds in (\ref{rj:eq:M}) also yields the required loss barrier:
\begin{equation}\label{rj:eq:barrier}
 \inf_{\theta\in\U\setminus\U_0}F(\theta)
 \ge\frac1{16}\left(\frac18\right)^2
 =\frac1{1024}=:l_0.
\end{equation}

On $\U$, the smallest eigenvalue of $\theta\theta^\top$ is at
least $3/4$. Using the eigenvalue bounds for $\mathcal M$, we obtain that
\begin{equation}\label{rj:eq:PL}
 \|\nabla F(\theta)\|_F^2
 \ge\frac34\|\mathcal M E_\theta\|_F^2
 \ge\frac3{16}\langle E_\theta,\mathcal M E_\theta\rangle
 =\frac34F(\theta).
\end{equation}
Thus the local gradient domination condition in Assumption~\ref{ass:geometry} holds with
$\alpha=3/4$ and $\beta=1/2$. Moreover, on $\U_1$,
$\|\nabla F(\theta)\|_F\le\sqrt6/8$.
Choose the global Lipschitz constant $C_L$ large enough that
$C_L\ge16$. Then $\overline C/C_L<1/48<d_1$, which also verifies
the distance condition used in Lemma~\ref{lem:gradient_upbd}.

The objective is nevertheless non-convex even within $\U_0$.
Let $J=\left(\begin{smallmatrix}0&-1\\1&0\end{smallmatrix}\right)$.
For $s<1$ sufficiently close to one and $\tau$ sufficiently small,
$sI_2+\tau J\in\U_0$, and
\begin{equation}\label{rj:eq:negative}
 F(sI_2+\tau J)=\frac14(s^2+\tau^2-1)^2,
 \qquad
 \left.\frac{d^2}{d\tau^2}F(sI_2+\tau J)\right|_{\tau=0}
 =s^2-1<0.
\end{equation}
Negative curvature therefore occurs arbitrarily close to a zero-loss
solution.

\subsection{Dependent observations and conditional noise bounds}
\label{rj:sec:chain}

Let $\{\xi_m\}_{m\ge1}$ be a stationary Markov chain on
$\{1,2,3,4\}$ with uniform marginal law $\pi$ and transition matrix ($I_4$ is the $4\times 4$ identity matrix)
\[
 P_\rho=\rho I_4+(1-\rho)\Pi,\qquad
 \Pi=\mathbf1\pi^\top,\qquad \pi=(1/4,1/4,1/4,1/4)^\top,\qquad 0<\rho<1.
\]
At each transition, the chain retains its current label with
probability $\rho$ and otherwise draws a label uniformly.
Since $\Pi^2=\Pi$,
\begin{equation}\label{rj:eq:phi}
 P_\rho^k=\rho^kI_4+(1-\rho^k)\Pi,
 \qquad \phi_\xi(k)=\frac32\rho^k.
\end{equation}
The mixing formula follows from Definition~\ref{def:raw-mixing}:
the largest total-variation distance between a distribution on four
states and the uniform law is $3/4$, attained by a point mass.

We first verify the moment assumption. On $\U=\{\theta:\|E_\theta\|_F\le 1/4\}$,
$\|\theta\|_2^2 = \|\theta \theta^\top\|_2\leq 1+\|E_\theta\|_2\le1+\|E_\theta\|_F\leq 5/4$, and
$\|A_z\|_F=1$, so
\[
 \|\nabla f(\theta;z)\|_F^2
 \le5f(\theta;z)\le20F(\theta).
\]
Finite averaging gives the stationary consistency identity
$\sum_z\pi_z\nabla f(\theta;z)=\nabla F(\theta)$ and the same
upper bound for $\|\nabla F(\theta)\|_F^2$. We set
$e(\theta;z):=\nabla f(\theta;z)-\nabla F(\theta)$, then
\begin{equation}\label{rj:eq:D80}
 \|e(\theta;z)\|_F^2\le80F(\theta),
 \qquad \theta\in\U,\quad \text{for}\quad z\in\{1,2,3,4\}.
\end{equation}
As in Proposition~\ref{prop:finite-training-noise}, this bound holds
for every sample, so it remains valid under any conditional law at
the random iterate $\theta_t$. On $\Omega_t$, both moments in
\eqref{noise:direct-conditional-p}, with $p=2$, are at most
$80F(\theta_t)$. Assumption~\ref{assumpt:noise2} therefore holds
with $\sigma=1$ and $K_2=160$.

For completeness, the bias and fluctuation bounds can also be checked
directly. Use consecutive mini-batches as in
\eqref{eq:minibatch-update}, with deterministic initialization and
batch sizes, and keep $\theta_t$ fixed while collecting each batch.
Write $R_j=e(\theta_t;\xi_{S_t+j})$. The transition formula and
the zero stationary mean of $e$ give, for $t\ge1$,
$\mathbb E_t[R_j]=\rho^j e(\theta_t;\xi_{S_t})$; at $t=0$ this
conditional mean is zero. For $i<j$, they also give
$\mathbb E_t[\langle R_i,R_j\rangle]
=\rho^{j-i}\mathbb E_t\|R_i\|_F^2$.
Averaging these identities and using \eqref{rj:eq:D80} yields,
on $\Omega_t$,
\begin{align}
 \|b_t\|_F^2
 &\le80\left(\frac1{B_t}\sum_{j=1}^{B_t}\rho^j\right)^2
       F(\theta_t),\label{rj:eq:directbias}\\
 \mathbb E_t[\|\varepsilon_t\|_F^2]
 &\le\frac{80}{B_t^2}
       \left[B_t+2\sum_{k=1}^{B_t-1}(B_t-k)\rho^k\right]
       F(\theta_t).\label{rj:eq:directvar}
\end{align}
These verify Assumption~\ref{assumpt:noise1} with the same
$\sigma=1$. They are also bounded by the coefficients in
\eqref{mb:lp-coefficient-formulas} with $p=2$ and $K_2=160$,
since $\phi_\xi(k)^{1/2}\ge\rho^k$.

All the joint assumptions are therefore satisfied. Since
$\sum_{k\ge1}\phi_\xi(k)^{1/2}<\infty$, the coefficients for
a fixed batch size satisfy $\kappa_B^2=O(B^{-2})$ and
$v_B=O(B^{-1})$. A sufficiently large batch consequently meets
the condition in Theorem~\ref{thm:minibatch-pl}. Finally,
$\theta_0=(1-h)I_2$ lies in $\U_0$ for sufficiently small
$h>0$ and has positive loss
$F(\theta_0)=h^2(1-h/2)^2\to0$ as $h\downarrow0$.
Thus the provided example also admits the low-loss initializations required
by the theorem.

\section{Gradient bound and descent lemma}\label{app:gradient-descent}
This appendix proves the two estimates that underlie the convergence
analysis. Lemma~\ref{lem:gradient_upbd} bounds $\|\nabla F\|$ by $F$ itself, using non-negativity and smoothness of $F$.
Lemma~\ref{lem:one-step} then combines this bound with the stochastic
gradient decomposition from Section~\ref{sec:sg-decomposition} to obtain
the localized descent inequality~\eqref{eqn:one-step}. The proof keeps the
conditional bias and the centered fluctuations separate and accounts for
the event that the iterates remain in the local region. These estimates
apply to both sampling schemes; their specific bias and variance bounds
are supplied by Appendix~\ref{sec:mixing}.

\subsection{Proof of Lemma~\ref{lem:gradient_upbd}}\label{app:c1}
\begin{proof}
This proof is originally from \citep{wojtowytsch2023noise} and adapted by \citep{anlu2025local}. We present it here just for completeness. 
    The statement is trivially true of $\nabla F(\theta)=0$, so we only consider the case where $\nabla F(\theta)\neq 0$. Let us define a function 
    \begin{equation}
        g(t) = F(\theta - t\nu),\quad \nu = \frac{\nabla F(\theta)}{\|\nabla F(\theta)\|},
    \end{equation}
    then $g'(0) = -\nu\cdot \nabla F(\theta) = -\|\nabla F(\theta)\|$ and 
    \begin{equation}
        \|g'(t)-g'(0)\| \leq \|\nabla F(\theta-t\nu)-\nabla F(\theta)\|\leq C_L t,
    \end{equation}
    based on  both $\theta, \theta-t\nu \in \U_1$ and the $C_L$-smoothness assumption. With that,
    \begin{equation}
        g(t) = g(0) +\int_0^t g'(s) ds \leq F(\theta)-\|\nabla F(\theta)\|t+\frac{C_L}{2} t^2.
        \end{equation}
  By taking $t= -\frac{\|\nabla F(\theta)\|}{C_L}$, the right side bound achieves the minimum and it implies that
  \begin{equation}
      \text{RHS} = F(\theta)-\frac{\|\nabla F(\theta)\|^2}{2 C_L}\geq 0.
  \end{equation}
 Because both $\theta, \theta-t\nu \in \U_1$, due to the choice of $t$ and $\text{dist}(\U,\U_1^c)= d_1\geq \frac{\bar{C}}{C_L}$, we ensure that $\theta-t\nu \in \U$ for all $\theta\in \U$.
\end{proof}
\subsection{Proof of Lemma~\ref{lem:one-step}}

\begin{proof}

Take the interpolation $\theta_{t+s} = \theta_t - s\eta_t \nabla f(\theta_k,\xi_k)$ for $s\in[0,1]$, we have that
\begin{equation}\label{s_0}
 \begin{aligned}
 F(\theta_{t+1})&-F(\theta_t) = \int_0^1\frac{d}{ds} F\bigl(\theta_t-s\eta \nabla f(\theta_t; \xi_t)\bigr) ds\\
 &=-\eta_t \int_0^1 \nabla F(\theta_{t+s})\cdot \nabla f(\theta_t;\xi_t) ds\\
 &= -\eta \int_0^1 \nabla F(\theta_{t})\cdot \nabla_t f(\theta_t;\xi_t) ds-\eta \int_0^1  (\nabla_t F(\theta_{t+s})-\nabla F(\theta_t))\cdot \nabla f(\theta_t;\xi_t) ds\\
 &\leq -\eta_t \nabla F(\theta_t) \cdot \nabla f(\theta_t;\xi_t) + \eta C_L\int_0^1 \|\theta_{t+s}-\theta_t\|\|\nabla f(\theta_t; \xi_t)\|ds\\
 & = -\eta_t \nabla F(\theta_k) \cdot \nabla f(\theta_k;\xi_k) +\eta_t^2 C_L\int_0^1 s\|\nabla f(\theta_t; \xi_t)\|^2ds\\
 & = -\eta_t \nabla F(\theta_k) \cdot \nabla f(\theta_t;\xi_t) +\frac{\eta_t^2}{2} C_L\|\nabla f(\theta_t; \xi_t)\|^2,
 \end{aligned}
 \end{equation}
where we apply the $C_L-$smoothness assumption in the middle inequality above. Therefore, we have 
\begin{equation}
\begin{aligned}\label{eqn:jul18}
    F(\theta_{t+1})
&\leq F(\theta_{t})
-
\eta_t\inner{\nabla F(\theta_{t})}{G_t}
+
\frac{C_L\eta_t^2}{2}\norm{G_t}^2\\
&=
F(\theta_{t})
-
\eta_t\norm{\nabla F(\theta_{t})}^2
-
\eta_t\inner{\nabla F(\theta_{t})}{b_t}
-
\eta_t\inner{\nabla F(\theta_{t})}{\eps_t}
+
\frac{C_L\eta_t^2}{2}\norm{G_t}^2.
\end{aligned}
\end{equation}
Here, right hand side of (\ref{eqn:jul18}) stays non-negative
\begin{equation}\label{eqn:nonnegative}
    F(\theta_{t})
- \eta_t\inner{\nabla F(\theta_{t})}{G_t}
+\frac{C_L\eta_t^2}{2}\norm{G_t}^2\geq 0
\end{equation}
due to $\norm{\nabla F(\theta_t)}^2\leq 2C_L F(\theta_t)$ on $\Omega_t$ and Cauchy-Schwarz inequality.

Moreover, Young's inequality gives that
\begin{equation}
   -\inner{\nabla F(\theta_{t})}{b_t}
\le
\frac{1}{2}\norm{\nabla F(\theta_{t})}^2
+
\frac{1}{2}\norm{b_t}^2. 
\end{equation}
In addition, we multiply (\ref{eqn:jul18}) with $\one_{\Omega_{t+1}}$, and using the decreasing property $\one_{\Omega_{t+1}}\leq \one_{\Omega_{t}}$ accompanied with (\ref{eqn:nonnegative}), we have the following localized path-wise descent estimate:
\begin{equation}
\begin{aligned}
\label{eqn:localized-pathwise-descent}
   F(\theta_{t+1})\one_{\Omega_{t+1}}
    \leq \Big(F(\theta_t)
    -\frac{\eta_t}{2}\|\nabla F(\theta_t)\|^2
    -\eta_t
    \left\langle
        \nabla F(\theta_t),\eps_t
    \right\rangle
    +
    \frac{\eta_t}{2}
    \|b_t\|^2+
    \frac{C_L\eta_t^2}{2}
    \|G_t\|^2\Big)\one_{\Omega_{t}}.
\end{aligned}
\end{equation}

Taking $\E$ in (\ref{eqn:localized-pathwise-descent}), notice that $\E[\left\langle
        \nabla F(\theta_t),\eps_t
    \right\rangle] = \E[\left\langle
        \nabla F(\theta_t),\E_t[\eps_t]
    \right\rangle] = 0$, we obtain that
\begin{equation}
\begin{aligned}\label{eqn:one-step-descent}
\E&\left[
        F(\theta_{t+1})\one_{\Omega_{t+1}}
    \right]
    \leq \E\Big[\Big(F(\theta_t)
    -\frac{\eta_t}{2}\|\nabla F(\theta_t)\|^2\Big)\one_{\Omega_{t}}\Big]
    +
    \frac{\eta_t}{2}
    \E\left[\|b_t\|^2\one_{\Omega_{t}}\right]+
    \frac{C_L\eta_t^2}{2}
    \E\left[\|G_t\|^2\one_{\Omega_{t}}\right]
\end{aligned}
\end{equation}
Moreover, using the tower property, the conditional orthogonality between $\E_t[G_t]$ and $\eps_t$, as well as Assumption~\ref{assumpt:noise1}, the last term above can be bounded by 
\begin{equation}\label{eqn:Gt2_bound}
    \begin{aligned}
    \E\left[
        \|G_t\|^2\one_{\Omega_t}
    \right]
    &\leq
    2\E\left[
        \|\nabla F(\theta_t)\|^2
        \one_{\Omega_t}
    \right]
    +
    2
    \E\left[
        \|b_t\|^2
        \one_{\Omega_t}
    \right]
    + \E\left[\E_t[\|\eps_t\|^2]
        \one_{\Omega_t}
    \right]\\
    &\leq 2\E\left[
        \|\nabla F(\theta_t)\|^2
        \one_{\Omega_t}
    \right]+\left(2\sigma\kappa_t^2+\sigma v_t\right)\E[F(\theta_t)\one_{\Omega_t}].
\end{aligned}
\end{equation}
Plug (\ref{eqn:Gt2_bound}) back to (\ref{eqn:one-step-descent}), and apply Assumption~\ref{assumpt:noise1} again, we conclude that
\begin{equation}
\begin{aligned}
    \E\left[
        F(\theta_{t+1})\one_{\Omega_{t+1}}
    \right]
   &\leq 
    \Big(1+\frac{\eta_t\sigma\kappa_t^2}{2}+\frac{C_L\eta_t^2\sigma v_t}{2}+C_L \eta^2\sigma \kappa_t^2 \Big)\E\left[
        F(\theta_{t})\one_{\Omega_{t}}
    \right]\\
    &\quad +\Big(C_L\eta_t^2-
    \frac{\eta_t}{2}\Big)\E\left[
        \|\nabla F(\theta_t)\|^2
    \one_{\Omega_t}
    \right].
    \end{aligned}
\end{equation}
As long as $\eta_t\leq \frac{1}{4C_L}$, with the local gradient domination assumption, and $a_t := \frac{\eta_t\sigma\kappa_t^2}{2}+\frac{C_L\eta_t^2\sigma v_t}{2}+C_L \eta_t^2\sigma \kappa_t^2$, we have the one-step descent inequality:
\begin{equation}
    \E\left[
        F(\theta_{t+1})\one_{\Omega_{t+1}}
    \right]\leq (1+a_t) \E\left[
        F(\theta_{t})\one_{\Omega_{t}}
    \right] - \frac{\alpha \eta_t}{4}\E\left[
        F(\theta_{t})^{2\beta}\one_{\Omega_{t}}
    \right].
\end{equation}
\end{proof}

\section{Proofs of the subsampling case}\label{app:subsampling-proofs}
\subsection{Proof of Theorem~\ref{thm:subsampling-pl}}

\begin{proof}
With \(\beta=1/2\), Lemma~\ref{lem:one-step} and $\eta\leq 1/(4C_L)$ gives
\begin{equation}\label{eqn:sep51}
    \E\left[
        F(\theta_{t+1})\one_{\Omega_{t+1}}\right]\leq 
    \Big(1+\eta\sigma\left(\frac{3}{4}\kappa_t^2+\frac{v_t}{8}\right)\Big)\E\left[
        F(\theta_{t})\one_{\Omega_{t}}
    \right]-\frac{\alpha\eta }{4}\E\left[
      F(\theta_t)^{2\beta}
    \one_{\Omega_t}
    \right]
\end{equation}
Suppose that $\alpha \geq 12\sigma \left(\frac{3}{4}\kappa_t^2+\frac{v_t}{8}\right) = \sigma \left(9\kappa_t^2+\frac{3 v_t}{2}\right)$, then the iteration gives 
\begin{equation}
\E\left[   F(\theta_{t+1})\one_{\Omega_{t+1}}\right]\leq \rho_r\E\left[
        F(\theta_t)\one_{\Omega_t}
    \right],\qquad  
    \rho_r
    :=1-\frac{\alpha \eta}{6}.
\end{equation}
To ensure that $0<\rho_r<1$, we need 
\begin{equation}
    0<\eta<
    \min\left\{
        \frac{1}{4 C_L},
        \frac{6}{\alpha}
    \right\}.
\end{equation}
Next we need control first exit from \(\U_0\). In other words,  we need to show that there exists a positive probability for $\Omega_\infty$ to occur.  

The expected length of a single localized update, using (\ref{eqn:Gt2_bound}), gives that
\begin{equation}
    \begin{aligned}
        \E&\left[
        \|\theta_{t+1}-\theta_t\|
        \one_{\Omega_t}
    \right]
    =\eta\E\left[
        \|G_t\|\one_{\Omega_t}
    \right]\leq  \eta
    \left(\mathbb E\left[
            \|G_t\|^2\one_{\Omega_t}
        \right]
    \right)^{1/2}\\
    &\leq  \eta \sqrt{4C_L+2\sigma \kappa_t^2+\sigma v_t}~\E\left[
        F(\theta_{t})\one_{\Omega_{t}}
    \right]^{1/2}.
    \end{aligned}
\end{equation}

Using Lemma~\ref{lem:mixingrate-subsampling} in our subsampling setting, that is 
\begin{equation}
     \kappa_t^2
  =
 K_p \phi(r)^{2-2/p},
  \qquad
  v_t=K_p,
\end{equation}
and set $K_*= 4C_L+2\sigma K_p \phi(r)^{2-2/p}+\sigma K_p$.
In particular,
\begin{equation}
\label{eqn:localized-total-length}
    \sum_{t=0}^{\infty}
    \mathbb E\left[
        \|\theta_{t+1}-\theta_t\|
        \one_{\Omega_t}
    \right]
    \leq
    \frac{
        \eta\sqrt{K_* F(\theta_0)}
    }{
        1-\sqrt{\rho_r}
    }.
\end{equation}

Since $\theta_0\in \U_0$, the event $\Omega_0$ occurs.
As $\{\Omega_t\}_{t\geq 0}$ is decreasing, we define the disjoint
first-exit events
\begin{equation}
\label{eq:first-exit-events}
    \widetilde\Omega_{t+1}
    :=
    \Omega_t\setminus\Omega_{t+1}
    =
    \Omega_t
    \cap
    \{\theta_{t+1}\notin \U_0\},
    \qquad
    t\geq0.
\end{equation}
Then
\begin{equation}
    \Omega_\infty^c
    =
    \bigcup_{t=0}^{\infty}
    \widetilde\Omega_{t+1}.
\end{equation}

For every $t\geq0$, we may split the first-exit event into the two disjoint
events
\begin{align}
    \mathcal J_{t+1}
    &:=
    \Omega_t
    \cap
    \{\theta_{t+1}\notin \U\},
    \label{eq:jump-exit-event}
    \\
    \mathcal S_{t+1}
    &:=
    \Omega_t
    \cap
    \{\theta_{t+1}\in \U\setminus \U_0\}.
    \label{eq:shell-exit-event}
\end{align}
Thus,
\begin{equation}
\label{eq:two-exit-types}
    \widetilde\Omega_{t+1}
    =
    \mathcal J_{t+1}
    \cup
    \mathcal S_{t+1}.
\end{equation}

We first bound the probability of $\mathcal J_{t+1}$. On this event $\mathcal J_{t+1}$, $\theta_t\in \U_0,~\theta_{t+1}\in \U^c$.
By the definition of $d_0$, we know that $\|\theta_{t+1}-\theta_t\|\geq d_0$.
Therefore, Markov's inequality yields
\begin{equation}
\begin{aligned}\label{eqn:J-bound}
    \mathbb P(\mathcal J_{t+1})
   &\leq
    \mathbb P\left(
        \|\theta_{t+1}-\theta_t\|
        \one_{\Omega_t}\geq d_0
    \right)\leq
    \frac{1}{d_0}
    \E\left[
        \|\theta_{t+1}-\theta_t\|\one_{\Omega_t}
    \right]\\
    &\leq \frac{\eta \rho_r^{t/2}}{d_0}\sqrt{K_*F(\theta_0)}.
    \end{aligned}
\end{equation}

Next, we consider the event $\mathcal S_{t+1}$, where all iterates up to
time $t$ lie in $\U_0\subseteq \U$, but $\theta_{t+1}\in \U\setminus \U_0$. Define $\Lambda_t:=\{\theta_k\in \U,\ \forall~k\le t\}$, which also forms a decreasing sequence of sets and $\Lambda_t\in \mathcal F_t$. We can replace $\one_{\Omega_t}$ by $\one_{\Lambda_t}$ to obtain contraction (\ref{eqn:sep51}) but conditioned on $\Lambda_t$. Considering the barrier condition that gives $F(\theta_{t+1})\geq l_0$, we have that
\[
    \mathcal S_{t+1}
    \subseteq
    \left\{
        F(\theta_{t+1})\one_{\Lambda_{t+1}}
        \geq l_0
    \right\},
\]
Hence, Markov's inequality gives 
\begin{equation}\label{eqn:S-bound}
    \mathbb P(\mathcal S_{t+1})
    \leq
    \frac{1}{l_0}
    \mathbb E\left[
        F(\theta_{t+1})\one_{\Lambda_{t+1}}\right]  \leq \frac{\rho_r^{t+1}}{l_0}F(\theta_0) 
\end{equation}
Combining (\ref{eq:two-exit-types}),
(\ref{eqn:J-bound}), and
(\ref{eqn:S-bound}), we obtain
\begin{equation}
\label{eq:first-exit-probability}
    \mathbb P(\widetilde\Omega_{t+1})
    \leq \frac{\eta \rho_r^{t/2}}{d_0}\sqrt{K_*F(\theta_0)}
    +
    \frac{\rho_r^{t+1}}{l_0}F(\theta_0).
\end{equation}
Since the first-exit events are disjoint,
\begin{align}
    \mathbb P(\Omega_\infty^c)
    &=
    \sum_{t=0}^{\infty}
    \mathbb P(\widetilde\Omega_{t+1})
    \notag\\
    &\leq
    \frac{
        \eta\sqrt{K_*F(\theta_0)}
    }{
        d_0
    }
    \sum_{t=0}^{\infty}\rho_r^{t/2}
    +
    \frac{F(\theta_0)}{l_0}
    \sum_{t=0}^{\infty}\rho_r^{t+1}
    \notag\\
    &=
    \frac{
        \eta\sqrt{K_*F(\theta_0)}
    }{
        d_0(1-\sqrt{\rho_r})
    }
    +
    \frac{
        \rho_rF(\theta_0)
    }{
        l_0(1-\rho_r)
    }.
\label{eq:inner-event-complement-bound}
\end{align}
Thus, for every $\delta\in(0,1)$, there exists $\varepsilon>0$ depending on $C_L,l_0, \rho_r, K_*, \eta$ such that if $F(\theta_0)\leq \varepsilon$, then
\begin{equation}
  \mathbb P(\Omega_\infty)
    \geq 1-\delta.  
\end{equation}
Conditioned on the event $\Omega_\infty$, we can conclude that for every $\gamma\in [1,\rho_r^{-1})$, 
\begin{equation}
    \lim_{t\to \infty} \gamma^t F(\theta_t) = 0.
\end{equation}
Moreover, by (\ref{eqn:localized-total-length}), $\{\theta_t\}_{t\geq 0}$ form a Cauchy sequence conditioned on $\Omega_\infty$, and for $\theta_0\in\U_0$,
\begin{equation}
   \lim_{t\to \infty} \theta_t =\theta_*\in \U_0
\end{equation}
For every $\delta>0$, there exists $\varepsilon>0$ such that if $F(\theta_0)\leq \varepsilon$, then with probability at least $1-\delta$, $\lim_{t\to \infty} \theta_t =\theta_*\in \U_0$ almost surely. Continuity of $F$ then yields $F(\theta_*)=0$.

\end{proof}

\subsection{Proof of Theorem~\ref{thm:subsampling-flat}}

\begin{proof} Recall $a_t= \frac{\eta_t\sigma\kappa_t^2}{2}+\frac{C_L\eta_t^2\sigma v_t}{2}+C_L \eta_t^2\sigma \kappa_t^2$. With our 
Lemma~\ref{lem:one-step} gives
\begin{equation}\label{eqn:sep61}
    \E\left[
F(\theta_{t+1})\one_{\Omega_{t+1}}\right]\leq 
    (1+a_t)\E\left[
        F(\theta_{t})\one_{\Omega_{t}}
    \right]-\frac{\alpha\eta_t}{4}\E\left[
      F(\theta_t)^{2\beta}
    \one_{\Omega_t}
    \right].
\end{equation}
Let $Y_t = F(\theta_t)\one_{\Omega_t}$. Since \(\sum_{t=0}^{\infty} a_t<\infty\), the Robbins--Siegmund theorem \citep{robbins1971convergence} implies that \(Y_t\) converges almost surely and
\begin{equation}
  \sum_{t=0}^\infty\eta_tY_t^{2\beta}<\infty
  \qquad\text{almost surely}.
  \label{eq:flat-weighted-sum}
\end{equation}
On \(\Omega_\infty\), \(Y_t=F(\theta_t)\).  If its limit were positive, (\ref{eq:flat-weighted-sum}) would contradict \(\sum_t\eta_t=\infty\).  This proves that $F(\theta_t)\to 0$ almost surely on $\Omega_\infty$.

We can improve this convergence result quantitatively. Using Jensen's inequality, we have
\begin{equation}
  y_{t+1}
  \le
  (1+a_t)y_t
  -
  \frac{\alpha}{4}\eta_t y_t^{2\beta},
  \qquad
  y_t\defeq\E[Y_t]= \E[F(\theta_t)\one_{\Omega_t}].
  \label{eq:flat-deterministic-recursion}
\end{equation}
With $\bar{a}:= \sup_{t\ge 0} a_t,~ A: = \sum_{t=0}^\infty a_t<\infty,~P_t:=\prod_{s=0}^{t-1}(1+a_s)\geq 1$, let $z_t=y_t/P_t$, we reorganize the above inequality to obtain that

\begin{equation}
\label{eq:beta-large-z-recursion-exact}
\begin{aligned}
    z_{t+1}
    &\le
    z_t
    -\frac{\alpha \eta_t}{4(1+a_t)}
    z_t^{2\beta}\leq z_t
    -\frac{\alpha \eta_t}{4(1+\bar{a})}
    z_t^{2\beta}
\end{aligned}
\end{equation}

We only consider the case when $F(\theta_0)\neq 0$, otherwise it is trivial. When $F(\theta_0)> 0$,  convexity of $x\mapsto x^{-r}$ gives
\begin{equation}
\label{eq:beta-large-z-rate}
    z_t
    \le
    \left[
        F(\theta_0)^{-(2\beta-1)}
        +
      \frac{\alpha(2\beta-1)}{4(1+\bar a)}
        \sum_{s=0}^{t-1}\eta_s
    \right]^{-1/(2\beta-1)}.
\end{equation}
Therefore,
\begin{equation}
\label{eq:beta-large-Ybar-rate-final}
 \E\left[
        F(\theta_t)\one_{\Omega_t}
    \right]
    \le
    e^A
    \left[
        F(\theta_0)^{-(2\beta-1)}
        +
        \frac{\alpha(2\beta-1)}{4(1+\bar a)}
        \sum_{s=0}^{t-1}\eta_s
    \right]^{-1/(2\beta-1)}.
\end{equation}
In particular, since $\sum_{t=0}^{\infty}\eta_t=\infty$, let $T_t\defeq\sum_{s=0}^{t-1}\eta_s$,
\begin{equation}
\label{eq:beta-large-Ybar-rate-asymptotic}
    \E\left[
        F(\theta_t)\one_{\Omega_t}
    \right]
    =
    O\left(
            T_t
       ^{-1/(2\beta-1)}
    \right).
\end{equation}
To estimate the probability on $\Omega_{\infty}$, we take a slightly different strategy. Note that 
\begin{equation}
     \E\left[
        \|\theta_{t+1}-\theta_t\|^2
        \one_{\Omega_t}
    \right]=\eta_t^2\E\left[
        \|G_t\|^2\one_{\Omega_t}
    \right]\leq  \eta_t^2 \left(4C_L+2\sigma \kappa_t^2+\sigma v_t\right)~\E\left[
        F(\theta_{t})\one_{\Omega_{t}}
    \right].
\end{equation}
Using Lemma \ref{lem:mixingrate-subsampling}, we can replace $\kappa_t, v_t$ above, and write $K_t:=4C_L+2\sigma  K_p\phi(r_t)^{2-2/p}+\sigma K_p$.

Recall two disjoint events
\begin{align}
    \mathcal J_{t+1}
    &:=
    \Omega_t
    \cap
    \{\theta_{t+1}\notin \U\},
    \\
    \mathcal S_{t+1}
    &:=
    \Omega_t
    \cap
    \{\theta_{t+1}\in \U\setminus \U_0\}.
\end{align}
and 
\begin{equation}
    \Omega_\infty^c
=\bigcup_{t=0}^{\infty}\left(\mathcal J_{t+1}
    \cup
    \mathcal S_{t+1}\right).
\end{equation}
Then Chebysehv's inequality gives that
\begin{equation}
\begin{aligned}\label{eqn:sep71}
    \mathbb P(\mathcal J_{t+1})
   &\leq
    \mathbb P\left(
        \|\theta_{t+1}-\theta_t\|
        \one_{\Omega_t}\geq d_0
    \right)\leq
    \frac{1}{d_0^2}
    \E\left[
        \|\theta_{t+1}-\theta_t\|^2\one_{\Omega_t}
    \right]\\
    &\leq \frac{\eta_t^2}{d_0^2} K_t ~\E\left[
        F(\theta_{t})\one_{\Omega_{t}}
    \right].
    \end{aligned}
\end{equation}
And for $\mathcal S_{t+1}$, we consider the one-step outer event
\begin{equation}
\label{eq:one-step-outer-event}
    \Gamma_{t+1}
    :=
    \Omega_t
    \cap
    \{\theta_{t+1}\in \U\},
\end{equation}
which has the disjoint
decomposition
\begin{equation}
    \Gamma_{t+1}
    =
    \Omega_{t+1}
    \cup
    \mathcal S_{t+1}.
\end{equation}

Now we run the same proof argument for Lemma~\ref{lem:one-step}, but instead starting from multiplying both sides of (\ref{eqn:jul18}) by $\one_{\Gamma_{t+1}}$, and using (\ref{eqn:nonnegative}) accompanied with $\one_{\Gamma_{t+1}}\leq \one_{\Omega_{t}}$, we eventually obtain that
\begin{align}
\label{eq:exit-inclusive-localized-descent}
    \mathbb E\left[
        F(\theta_{t+1})\one_{\Gamma_{t+1}}
    \right]
    \leq (1+a_t)\E\left[
        F(\theta_{t})\one_{\Omega_{t}}
    \right]-\frac{\alpha\eta_t}{4}\E\left[
      F(\theta_t)^{2\beta}
    \one_{\Omega_t}
    \right].
\end{align}
Define the expected loss at the first shell exit by
\begin{equation}
\label{eq:shell-exit-loss}
    q_{t}
    :=
    \E\left[
        F(\theta_{t})\one_{\mathcal S_{t}}
    \right],
\end{equation}
together with $y_t= \E[F(\theta_t)\one_{\Omega_t}]$, we have
\[
    \mathbb E\left[
        F(\theta_{t+1})\one_{\Gamma_{t+1}}
    \right]
    =
    y_{t+1}+q_{t+1}.
\]
Dropping the last term in
(\ref{eq:exit-inclusive-localized-descent}), we obtain
\begin{equation}
\label{eq:shell-loss-recursion}
    y_{t+1}+q_{t+1}
    \leq
    (1+a_t)y_t,
\end{equation}
and thus,
\begin{equation}
\label{eq:weighted-shell-loss-recursion}
    \frac{y_{t+1}}{P_{t+1}}
    +
    \frac{q_{t+1}}{P_{t+1}}
    \leq
    \frac{y_t}{P_t}.
\end{equation}
Summing (\ref{eq:weighted-shell-loss-recursion}) from $t=0$ to $N-1$,
we obtain
\begin{equation}
\label{eq:shell-loss-telescoping}
    \frac{y_N}{P_N}
    +
    \sum_{t=0}^{N-1}
    \frac{q_{t+1}}{P_{t+1}}
    \leq
    F(\theta_0).
\end{equation}
Because $y_N\geq0$ and $q_{t+1}\geq0$, it follows, by letting
$N\to\infty$, that
\begin{equation}
\label{eq:weighted-shell-loss-sum}
    \sum_{t=0}^{\infty}
    \frac{q_{t+1}}{P_{t+1}}
    \leq
    F(\theta_0).
\end{equation}
Note that $q_{t+1}=\E\left[
        F(\theta_{t+1})\one_{\mathcal S_{t+1}}\right]\geq l_0 \mathbb P(\mathcal S_{t+1})$. Therefore, 
\begin{equation}\label{eqn:sep72}
    \sum_{t=0}^{\infty}
    \mathbb P(\mathcal S_{t+1})
\leq
    \frac{1}{l_0}
    \sum_{t=0}^{\infty}q_{t+1}
\leq
    \frac{e^A}{l_0}
    \sum_{t=0}^{\infty}
    \frac{q_{t+1}}{P_{t+1}}
    \leq
    \frac{e^AF(\theta_0)}{l_0}.
\end{equation}
Combining (\ref{eq:beta-large-Ybar-rate-final}), (\ref{eqn:sep71}), and (\ref{eqn:sep72}) together, we have 
\begin{equation}
\begin{aligned}
    \mathbb P(\Omega_\infty^c)
    &=  \sum_{t=0}^{\infty}\mathbb P(\mathcal J_{t+1})+
    \mathbb P(\mathcal S_{t+1})\\
    &\leq e^A F(\theta_0) \left(\frac{1}{d_0^2}\sum_{t=0}^\infty \eta_t^2K_t +\frac{1}{l_0}\right).
\end{aligned}
\end{equation}
Since $\sum \eta_t^2 K_t <\infty$, for every $\delta\in(0,1)$, there exists $\varepsilon>0$ depending on $A,l_0, d_0$ such that if $F(\theta_0)\leq \varepsilon$, then
\begin{equation}
  \mathbb P(\Omega_\infty)
    \geq 1-\delta.  
\end{equation}
Conditioned on $\Omega_{\infty}$,
\begin{equation}
    \lim_{t\to \infty} \theta_t = \theta_*\in \U_0, \quad \text{almost surely},
\end{equation}
and by continuity $F(\theta_*)=0$.
\end{proof}

\section{Proofs of the mini-batch sampling case}\label{app:minibatch-proofs}
\subsection{Proof of Theorem~\ref{thm:minibatch-pl}}
\label{app:proof-thm43}

\begin{proof}
The proof strategy is very similar to the subsampling case. For this fixed-batch algorithm,
$\kappa_t^2=\kappa_B^2$, $v_t=v_B$, so
Lemma~\ref{lem:one-step} and $\eta\leq 1/(4C_L)$ give that
\begin{equation}
    \E\left[
        F(\theta_{t+1})\one_{\Omega_{t+1}}\right]\leq 
    \Big(1+\eta\sigma\left(\frac{3}{4}\kappa_B^2+\frac{v_B}{8}\right)\Big)\E\left[
        F(\theta_{t})\one_{\Omega_{t}}
    \right]-\frac{\alpha\eta }{4}\E\left[
      F(\theta_t)^{2\beta}
    \one_{\Omega_t}
    \right]
\end{equation}

Note that for $B\ge1$,
\[
\kappa_B^2
 :=K_p\left(\frac1B\sum_{k=1}^B\phi_\xi(k)^{1-1/p}\right)^2,
 \qquad
 v_B:=\frac{K_p}{B}
       +\frac{2K_p}{B^2}
             \sum_{k=1}^{B-1}(B-k)\phi_\xi(k)^{1-1/p},
\]

Suppose that $\alpha \geq 12\sigma \left(\frac{3}{4}\kappa_B^2+\frac{v_B}{8}\right) = \sigma \left(9\kappa_B^2+\frac{3 v_B}{2}\right)$, then the iteration gives 
\begin{equation}
\E\left[   F(\theta_{t+1})\one_{\Omega_{t+1}}\right]\leq \rho_B\E\left[
        F(\theta_t)\one_{\Omega_t}
    \right],\qquad  
    \rho_B
    :=1-\frac{\alpha \eta}{6}.
\end{equation}
Let $K_*=4C_L+2\sigma \kappa_B^2+\sigma v_B$. Using the same argument in controlling the escaping probability, we have that
\begin{equation}
 \mathbb P(\Omega_\infty^c)
 \le
 \frac{\eta\sqrt{K_*F(\theta_0)}}
      {d_0(1-\sqrt{\rho_B})}
 +
 \frac{\rho_BF(\theta_0)}
      {l_0(1-\rho_B)}.
 \label{eq:appB-PL-confinement}
\end{equation}
Given $\delta\in(0,1)$, for example choose
\[
 \epsilon:=
 \min\left\{
 \left(
 \frac{\delta d_0(1-\sqrt{\rho_B})}
      {2\eta\sqrt{K_*}}
 \right)^2,
 \frac{\delta l_0(1-\rho_B)}{2\rho_B}
 \right\}.
\]
Then $F(\theta_0)\le\epsilon$ implies
$\mathbb P(\Omega_\infty)\ge1-\delta$.

Finally, fix $\lambda\in[1,\rho_B^{-1})$.
By  Tonelli's theorem,
\[
 \mathbb E\left[
     \sum_{t=0}^{\infty}\lambda^tF(\theta_t)\one_{\Omega_t}
            \right]
 \le
 \frac{F(\theta_0)}{1-\lambda\rho_B}
 <\infty.
\]
Hence $\sum_t\lambda^tY_t<\infty$ almost surely,
and therefore
\[
 \lambda^tF(\theta_t)\longrightarrow0
 \quad\text{almost surely on }\Omega_\infty.
\]
This conclusion holds simultaneously for all such $\gamma$
by first taking a countable set of admissible exponents
and then comparing with a larger exponent from that set.

It also implies that
\[
 \sum_{t=0}^{\infty}
 \|\theta_{t+1}-\theta_t\|\one_{\Omega_t}
 <\infty
 \quad\text{almost surely}.
\]
On $\Omega_\infty$, the sequence $\{\theta_t\}$ is
consequently Cauchy. Since $\U_0$ is closed, its limit
$\theta^*$ belongs to $U_0$. Finally, continuity gives
$F(\theta^*)=0$.

Together with (\ref{eq:appB-PL-confinement}), this proves
the asserted high-probability local convergence.
\end{proof}

\subsection{Proof of Theorem~\ref{thm:minibatch-flat}}
\label{app:proof-thm44}

\begin{proof}
We consider $\beta\in(1/2,1)$, and suppose
\[
 0<\eta_t\le\frac1{4C_L},\qquad
 \sum_{t=0}^{\infty}\eta_t=\infty,\qquad
 \sum_{t=0}^{\infty}\eta_t^2<\infty,\qquad
 \sum_{t=0}^{\infty}\eta_t\kappa_t^2<\infty.
\]
Lemma~\ref{lem:batch-bounds} provides the mixing coefficients bounds as
\begin{equation}
\begin{aligned}
    \kappa_t^2=K_p\left[
       \frac{1}{B_t}\sum_{k=1}^{B_t}\phi_\xi(k)^{1-1/p}
    \right]^2,\quad
    v_t=\frac{K_p}{B_t}
       +\frac{2K_p}{B_t^2}
          \sum_{k=1}^{B_t-1}(B_t-k)\phi_\xi(k)^{1-1/p},
\end{aligned}
\end{equation}
so that $\kappa_t, v_t<\infty$ for all $t\geq 0$.
Recall that $a_t:=
 \frac{\eta_t\sigma\kappa_t^2}{2}
 +\frac{C_L\eta_t^2\sigma v_t}{2}
 +C_L\eta_t^2\sigma\kappa_t^2$. Since $\sup_t\eta_t\leq 1/(4C_L)$, we can set a finite number
 \begin{align}
 A:=\sum_{t=0}^{\infty}a_t
 &\le
 \frac{3\sigma}{4}
       \sum_{t=0}^{\infty}\eta_t\kappa_t^2
 +
 \frac{C_L\sigma\sup_t v_t}{2}
       \sum_{t=0}^{\infty}\eta_t^2
 <\infty.
 \label{eq:appB-A-finite}
\end{align}
 Thus, consistently with Theorem~\ref{thm:subsampling-flat}, we can set
\[
 \bar a:=\sup_{t\ge0}a_t,\qquad
 P_t:=\prod_{s=0}^{t-1}(1+a_s),\qquad
 e^A:=\prod_{s=0}^{\infty}(1+a_s),\qquad
 T_t:=\sum_{s=0}^{t-1}\eta_s.
\]
Then $\bar a<\infty$,
$1\le P_t\le e^A\le e^A$,
and $T_t\to\infty$.

The proof strategy is very similar to what we have for Theorem~\ref{thm:subsampling-flat}. Note that Lemma~\ref{lem:one-step} gives
\begin{equation}
    \E\left[
F(\theta_{t+1})\one_{\Omega_{t+1}}\right]\leq 
    (1+a_t)\E\left[
        F(\theta_{t})\one_{\Omega_{t}}
    \right]-\frac{\alpha\eta_t}{4}\E\left[
      F(\theta_t)^{2\beta}
    \one_{\Omega_t}
    \right].
\end{equation}
 
Let $y_t := \E[F(\theta_t)\one_{\Omega_t}]$, and $z_t = y_t/P_t$, then we again obtain
\begin{align}
 z_{t+1}
 &\le
 z_t-\frac{\alpha\eta_tP_t^{2\beta-1}}
              {4(1+a_t)}z_t^{2\beta}
 \le
 z_t-\frac{\alpha\eta_t}
              {4(1+\bar a)}z_t^{2\beta}.
 \label{eq:appB-scalar-recursion}
\end{align}
We only consider the case when $F(\theta_0)\neq 0$, same arguments lead to
\begin{equation}
 \mathbb E[F(\theta_t)\one_{\Omega_t}]
 \le
 e^A\left[
 F(\theta_0)^{-(2\beta-1)}
 +\frac{\alpha(2\beta-1)}{4(1+\bar a)}T_t
 \right]^{-1/(2\beta-1)}.
 \label{eq:appB-polynomial-mean}
\end{equation}
In particular,
\[
 y_t=O\bigl((1+T_t)^{-1/(2\beta-1)}\bigr),
 \qquad
 y_t\le e^A F(\theta_0).
\]

Regarding controlling the escaping probability, same proof arguments also lead to
\begin{equation}
 \mathbb P(\Omega_\infty^c)
 \le
 e^A F(\theta_0)
 \left(
 \frac1{l_0}
 +\frac1{d_0^2}
       \sum_{t=0}^{\infty}\eta_t^2K_t
 \right),
 \label{eq:appB-general-confinement}
\end{equation}
with $K_t = 4C_L+2\sigma \kappa_t^2+\sigma v_t$,The quantity in parentheses is finite because
$\sum_{t=0}^{\infty}\eta_t\kappa_t^2<\infty, \sup_t\eta_t\leq 1/(4C_L)$, and $\sum_t\eta_t^2<\infty$.
For $\delta\in(0,1)$, we may take
\[
 \epsilon:=
 \frac{\delta}{
 e^A\left(
 l_0^{-1}
 +d_0^{-2}\sum_{t=0}^{\infty}\eta_t^2K_t
 \right)}
\]
therefore to ensure that
$\mathbb P(\Omega_\infty)\ge1-\delta$,
whenever $F(\theta_0)\le\epsilon$.

\begin{equation}
 T_t^\lambda F(\theta_t)\longrightarrow0
 \quad\text{almost surely on }\Omega_\infty,
 \qquad
 0<\lambda<\frac1{2\beta-1}.
 \label{eq:appB-as-polynomial-rate}
\end{equation}
Moreover, 
\begin{equation}
     \E\left[
        \|\theta_{t+1}-\theta_t\|^2
        \one_{\Omega_t}
    \right]=\eta_t^2\E\left[
        \|G_t\|^2\one_{\Omega_t}
    \right]\leq  \eta_t^2 \left(4C_L+2\sigma \kappa_t^2+\sigma v_t\right)~\E\left[
        F(\theta_{t})\one_{\Omega_{t}}
    \right],
\end{equation}
so that $\{\theta_t\}$ is a Cauchy sequence, and $ \lim_{t\to \infty} \theta_t = \theta_*$ conditioned on $\Omega_{\infty}$. 
Closedness of $\U_0$ gives $\theta^*\in U_0$, and continuity give
$F(\theta^*)=0$.
Combining this conclusion with
(\ref{eq:appB-general-confinement}) proves
the high-probability convergence of the iterates.
\end{proof}
\medskip
\noindent
\begin{remark}\label{app:rmk}
Suppose
\[
 \phi_\xi(k)\lesssim k^{-a},\qquad
 \eta_t=(t+1)^{-\gamma},\qquad
 B_t\sim(t+1)^\nu,\qquad
 \frac12<\gamma<1,\quad\nu>0.
\]
We give a sense in what parameter regime Theorem~\ref{thm:minibatch-flat} will hold. Regarding Lemma~\ref{lem:batch-bounds},
\begin{equation}
\begin{aligned}
    \kappa_t^2=K_p\left[
       \frac{1}{B_t}\sum_{k=1}^{B_t}\phi_\xi(k)^{1-1/p}
    \right]^2,\quad
    v_t=\frac{K_p}{B_t}
       +\frac{2K_p}{B_t^2}
          \sum_{k=1}^{B_t-1}(B_t-k)\phi_\xi(k)^{1-1/p},
\end{aligned}
\end{equation}
The elementary partial-sum estimates are
\[
 \sum_{k=1}^B \phi_\xi(k)^{1-1/p}=
 \begin{cases}
 O(B^{1-a\left(1-\frac1p\right)}),&0<a<1/\left(1-\frac1p\right),\\
 O(\log B),&a=1/\left(1-\frac1p\right),\\
 O(1),&a>1\left(1-\frac1p\right).
 \end{cases}
\]
Substituting these into the formulas in Lemma~\ref{lem:batch-bounds} gives (let $a_p = a\left(1-\frac1p\right)$)
\begin{equation}
 \kappa_t^2=
 \begin{cases}
 O(B_t^{-2a_p}),&0<a_p<1,\\
 O(B_t^{-2}\log^2B_t),&a_p=1,\\
 O(B_t^{-2}),&a_p>1,
 \end{cases}
 \qquad
 v_t=
 \begin{cases}
 O(B_t^{-a_p}),&0<a_p<1,\\
 O(B_t^{-1}\log B_t),&a_p=1,\\
 O(B_t^{-1}),&a_p>1.
 \end{cases}
 \label{eq:appB-mixing-rates}
\end{equation}
In particular,
\[
 \eta_t\kappa_t^2=
 \begin{cases}
 O((t+1)^{-\gamma-2\nu a\left(1-\frac1p\right)}),
      &0<a<1/\left(1-\frac1p\right),\\
 O((t+1)^{-\gamma-2\nu}\log^2(t+2)),
      &a=1/\left(1-\frac1p\right),\\
 O((t+1)^{-\gamma-2\nu}),
      &a>1/\left(1-\frac1p\right).
 \end{cases}
\]
Therefore, the bias-summability condition $\sum_{t=0}^{\infty}\eta_t\kappa_{B_t}^2<\infty$
in Theorem~\ref{thm:minibatch-flat} holds provided that
\begin{equation}
 \gamma+2\nu
 \min\left\{
       a\left(1-\frac1p\right),1
     \right\}
 >1.
\end{equation}
The same condition also covers the borderline case $a_p=1$,
because
\[
 \sum_{t=0}^{\infty}
 (t+1)^{-\gamma-2\nu}\log^2(t+2)<\infty
 \qquad\text{whenever }\gamma+2\nu>1.
\]
Moreover, $\sum_t\eta_t=\infty$ and
$\sum_t\eta_t^2<\infty$ follow from $1/2<\gamma<1$.

Finally, $T_t\sim t^{1-\gamma}$ as $t\to\infty$.
Substitution into (\ref{eq:appB-polynomial-mean}) then gives
\begin{equation}
 \mathbb E[F(\theta_t)\one_{\Omega_t}]
 =
 O\left(
 t^{-(1-\gamma)/(2\beta-1)}
 \right).
\end{equation}

\end{remark}

\end{document}